\documentclass[journal]{IEEEtran}

\usepackage[utf8]{inputenc}
\usepackage[T1]{fontenc}
\usepackage{cite}
\usepackage{amsmath,amssymb}
\usepackage{graphicx}
\usepackage{booktabs}
\usepackage{tabularx}
\usepackage{array}
\usepackage{listings}
\usepackage{xcolor}
\usepackage{microtype}
\usepackage{textcomp}
\usepackage[scaled=0.84]{inconsolata}
\PassOptionsToPackage{hyphens}{url}
\usepackage[hidelinks]{hyperref}

\newcommand{\code}[1]{\texttt{\upshape #1}}
\newcolumntype{Y}{>{\raggedright\arraybackslash}X}

\newcommand{\maybegraphic}[3]{%
  \IfFileExists{#1}{%
    \includegraphics[width=#2]{#1}%
  }{%
    \fbox{%
      \parbox[c][3.2cm][c]{0.92\linewidth}{%
        \centering\small\itshape
        [Placeholder for \texttt{\detokenize{#1}}]\par\vspace{4pt}
        #3%
      }%
    }%
  }%
}

\lstdefinestyle{matlabstyle}{
  language=Matlab,
  basicstyle=\ttfamily\footnotesize,
  keywordstyle=\color{blue!70!black}\bfseries,
  commentstyle=\color{green!45!black}\itshape,
  stringstyle=\color{purple!70!black},
  breaklines=true,
  frame=single,
  rulecolor=\color{black!30},
  showstringspaces=false,
  tabsize=4,
  captionpos=t
}

\begin{document}

\title{A Native MATLAB Toolkit for the Robolink CoDrone EDU: Serial Protocol Driver, Flight Interface, and Mission Planner}

\author{Abhishek~Phadke% <- Add co-authors here if applicable
\thanks{A.~Phadke is with [ADAPT Lab, School of Engineering and Computing, Christopher Newport University, Newport News, Virginia, USA] (e-mail: abhishek.phadke@cnu.edu).}%
\thanks{Source code is available at \url{https://github.com/abhishekphadke/CoDrone-app}.}}

\markboth{}%
{Phadke: A Native MATLAB Toolkit for the Robolink CoDrone EDU}

\maketitle

\begin{abstract}
Small programmable quadcopters are widely used in engineering education, yet both classroom mini-drone families officially supported by MathWorks The Parrot minidrones and the Ryze Tello series---have been discontinued. The Robolink CoDrone EDU is an actively produced classroom quadcopter officially supported only in Blockly and Python, with MATLAB listed as unsupported. This paper presents a native, toolbox-free MATLAB toolkit that controls the CoDrone EDU directly over the USB serial link of its Smart Controller without a Python bridge. The toolkit consists of a serial protocol driver (\code{CoDroneEDU}), a manual flight interface with live telemetry and logging (\code{CoDroneApp}), a mission planner (\code{CoDroneMission}), and a connection diagnostic (\code{CoDroneDiagnose}). The planner compiles constrained English commands, interactive waypoints, and six parametric patterns into one command format, rejects unrecognized text, and adds host-side altitude hold, obstacle avoidance, and command recording. The driver identifies the controller by USB vendor ID (\code{0x0483}), runs a handshake covering six diagnostic outcomes, and conditionally switches non-relaying controllers to \code{LINK} mode. The paper also documents the serial protocol recovered from the vendor's publicly distributed Python library. Hardware-free verification against an emulated Smart Controller uncovered six defects; after correction, all 30 command paths matched the vendor library byte for byte, all 8 connection scenarios returned the expected verdict, and the parser passed all 93 regression phrases. Hardware operation is demonstrated qualitatively; quantitative flight evaluation is left to future work.
\end{abstract}


% ============================================================================
\section{Introduction}
\label{sec:intro}

\IEEEPARstart{S}{mall} quadcopters are widely adopted in engineering and STEM education ~\cite{202503.0524} as accessible platforms for programming, sensing, and feedback control. Reported classroom applications span simulated quadrotor plants for undergraduate control laboratories~\cite{khan2017}, open-source nano quadrotors for teaching and research~\cite{giernacki2017}, programmable drones in student projects and competitions~\cite{petrovic2023}, and secondary-school STEM curricula~\cite{yeung2025}. The Robolink CoDrone EDU is a lightweight, sensor-equipped quadcopter built specifically for classroom use~\cite{robolink_codrone,robolink_spec_std}. Robolink officially supports it in web-based Blockly and Python~\cite{robolink_codrone}, Texas Instruments provides a Python module for TI-Nspire CX~II calculators~\cite{ti_nspire}, the Carnegie Mellon Robotics Academy publishes a dedicated curriculum~\cite{cmra_curriculum}, and the Robotics Education \& Competition (REC) Foundation uses it as the official hardware platform for its Aerial Drone Competition~\cite{recf_adc}.

MATLAB is a standard computational environment across undergraduate engineering curricula, and MathWorks provides hardware support packages for controlling Ryze Tello and Parrot drones and reading their telemetry~\cite{mathworks_drones,mathworks_tello,mathworks_parrot}. However, no official support package exists for the CoDrone EDU, and Robolink explicitly lists MATLAB among unsupported platforms~\cite{robolink_codrone}. Moreover, adopting a vendor-supported classroom drone exposes courses to hardware discontinuation: a control laboratory at the Technion built on Parrot minidrones had to develop a custom open-source replacement after Parrot discontinued its minidrones~\cite{attias2024}, and DJI subsequently wound down its education division and discontinued the Ryze Tello and Tello EDU lines in late 2023 and early 2024~\cite{singh2023}. Instructors who wish to pair MATLAB with an actively manufactured classroom quadcopter such as the CoDrone EDU must therefore either invoke the vendor's Python library through MATLAB's Python interface (\code{pyenv})~\cite{mathworks_pyenv} or implement the binary serial protocol natively from the library's publicly distributed source code.

\begin{figure}[!t]
  \centering
  \maybegraphic{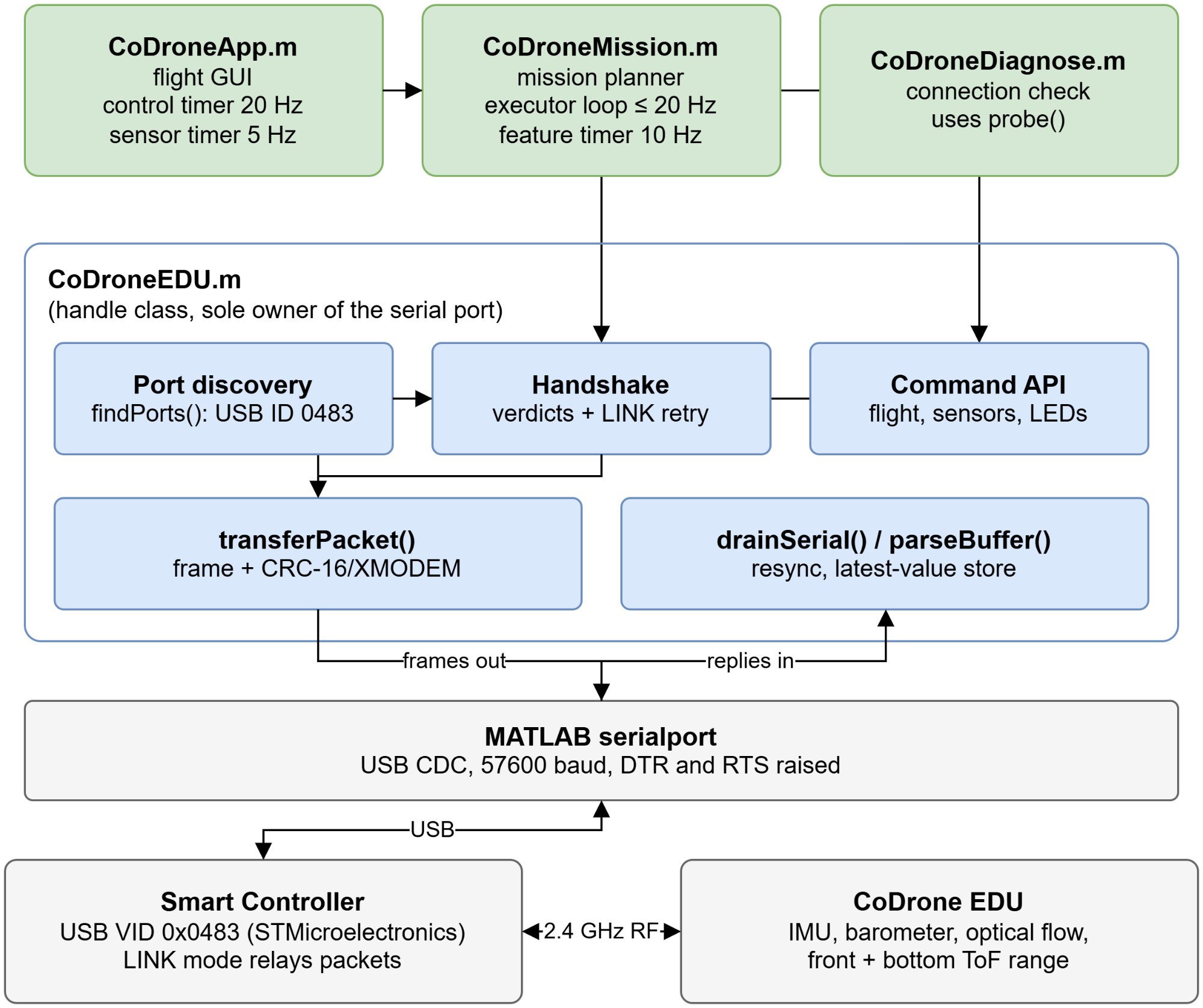}{\columnwidth}{Architecture diagram}
  \caption{Toolkit architecture. Three MATLAB applications (and user scripts) share one \code{CoDroneEDU} driver instance, which owns the USB serial link to the Smart Controller; the controller relays frames to the drone over a 2.4\,GHz RF link.}
  \label{fig:architecture}
\end{figure}

This paper presents a toolbox-free MATLAB toolkit that communicates with the CoDrone EDU directly over the USB serial link of its Smart Controller, requiring neither Python nor add-on MATLAB toolboxes. As shown in Fig.~\ref{fig:architecture}, the toolkit consists of a handle-class driver (\code{CoDroneEDU}) that owns the serial link, a manual flight interface (\code{CoDroneApp}) with live telemetry displays and data logging, a mission planner (\code{CoDroneMission}), and a standalone connection diagnostic (\code{CoDroneDiagnose}).

The main contributions of this work are as follows:
\begin{enumerate}
  \item \textbf{Protocol documentation (Section~\ref{sec:protocol}):} A complete reference for the CoDrone EDU binary serial protocol used by the toolkit, covering frame layout, CRC-16/XMODEM checksumming, device addressing, data types, payload formats, and command opcodes recovered from the vendor's publicly distributed Python library.
  \item \textbf{Byte-verified native MATLAB driver (Sections~\ref{sec:driver} and~\ref{sec:verification}):} A base-MATLAB handle-class driver whose transmitted frames were verified byte for byte against reference frames generated by the vendor library across all 30 tested command paths.
  \item \textbf{Diagnostic connection handshake with \code{LINK}-mode recovery (Section~\ref{sec:driver}):} A port-discovery and handshake procedure that selects the Smart Controller by USB vendor ID, distinguishes port, controller, edition, and drone-state faults across six diagnostic outcomes, and automatically attempts \code{LINK}-mode recovery when a controller does not relay packets.
  \item \textbf{Toolbox-free flight GUI and unified mission planner (Section~\ref{sec:apps}):} A manual flight interface with artificial-horizon, altitude, and logging displays, coupled with a mission planner that compiles constrained English instructions, interactive waypoints, and six parametric patterns into one uniform command format with host-side safety features.
  \item \textbf{Hardware-free verification methodology (Section~\ref{sec:verification}):} A reproducible test harness using an emulated Smart Controller over a virtual serial port (\code{socat}), combined with static analysis and a 93-phrase parser test suite, which identified six defects prior to hardware evaluation.
\end{enumerate}

The remainder of this paper is organized as follows. Section~\ref{sec:related} reviews related work and positions the toolkit against existing platforms. Section~\ref{sec:platform} summarizes the CoDrone EDU hardware and communication path, and Section~\ref{sec:protocol} specifies its serial protocol. Sections~\ref{sec:arch} through~\ref{sec:apps} describe the toolkit architecture, driver design, and applications. Section~\ref{sec:verification} presents the hardware-free verification results, Section~\ref{sec:demo} provides a qualitative hardware demonstration, Section~\ref{sec:limitations} discusses architectural limitations and planned flight experiments, and Section~\ref{sec:conclusion} concludes the paper.

% ============================================================================
\section{Related Work}
\label{sec:related}

\subsection{MATLAB Hardware Support and Native vs.\ Bridged Drivers}
MathWorks maintains official hardware support packages for two small-drone families~\cite{mathworks_drones}: Ryze Tello drones (since R2020a), supporting basic flight maneuvers, telemetry reads, and camera streaming~\cite{mathworks_tello}, and Parrot drones (since R2019a), supporting flight control and navigation telemetry~\cite{mathworks_parrot}. Neither package supports the CoDrone EDU, and both target hardware lines that have since been discontinued by their manufacturers~\cite{attias2024,singh2023}.

When official MATLAB hardware support is absent, instructors commonly consider bridging to a vendor's Python SDK through MATLAB's Python interface (\code{pyenv})~\cite{mathworks_pyenv}. While a Python bridge avoids reimplementing the low-level protocol, it introduces an external Python runtime dependency, version-compatibility constraints between MATLAB and Python interpreters, cross-language data-type marshaling overhead, and potential synchronization issues when the wrapped library manages its own background serial receive thread. Implementing a native MATLAB driver over \code{serialport} eliminates these runtime dependencies at the cost of manually tracking future protocol revisions.

\subsection{Quadrotor Platforms for Control Engineering Education}
Several academic platforms integrate quadrotors with MATLAB/Simulink for control education. Khan et~al.~\cite{khan2017} developed a MATLAB graphical teaching environment centered on a simulated Simulink quadrotor plant for PID and linear-quadratic regulator laboratory exercises, evaluating learning outcomes via student grades and surveys. Giernacki et~al.~\cite{giernacki2017} evaluated the open-source Crazyflie~2.0 nano quadrotor for robotics and control education, pairing it with a flight-data client, the MATLAB/Simulink-based 4FLY simulator, and Kinect-based external position control. Attias et~al.~\cite{attias2024} replaced discontinued Parrot minidrones in an undergraduate control course with an open-source ArduPilot quadcopter interfaced to Simulink over Wi-Fi via MAVLink.

These platforms primarily target controller synthesis in Simulink using simulated, open-source, or custom-built hardware. By contrast, the present toolkit operates strictly in base MATLAB without Simulink or toolbox dependencies and targets an off-the-shelf, shrouded classroom drone already deployed in schools and university outreach programs.

\subsection{Programmable Drones in Pre-University STEM and Competitions}
In pre-university education, Petrovi{\v{c}} and Ver{\v{c}}im{\'a}k~\cite{petrovic2023} reported three years of educational robotics competitions built around the Tello drone, noting its programmability in Scratch, Node.js, and Python and providing Python/OpenCV tutorials for camera-based challenges. Yeung et~al.~\cite{yeung2025} designed a drone-enabled STEM curriculum evaluated with 16 secondary-school students in Hong Kong across cognitive, psychomotor, and affective learning domains. Specifically for the CoDrone EDU, the Carnegie Mellon Robotics Academy offers a curriculum covering drone operation and autonomous navigation in Blockly and Python~\cite{cmra_curriculum}, and the REC Foundation runs the Aerial Drone Competition on the CoDrone EDU platform~\cite{recf_adc}. These programs rely on the vendor's block-based and Python environments rather than MATLAB.

\subsection{High-Level Mission Interfaces and Hardware-Free Protocol Verification}
High-level natural-language interfaces for UAV mission planning have attracted growing attention, particularly approaches that employ large language models (LLMs) to translate free-form instructions into robotic API calls~\cite{vemprala2024}. Although LLM-based translators handle open-ended phrasing, they introduce network and API dependencies, nondeterministic outputs, and safety-validation overhead that are often impractical in offline or introductory classrooms. The mission planner in this work adopts a complementary design: a deterministic, offline, rule-based constrained-English parser that explicitly rejects ambiguous or unsupported phrasing before execution.

For verifying communication stacks and flight software without risking physical hardware, open-source autopilot frameworks such as PX4~\cite{meier2015} decouple hardware drivers behind a cross-platform architecture that supports software-in-the-loop (SITL) and hardware-in-the-loop simulation. Applying that principle at the serial-driver layer, attaching an emulated Smart Controller to a virtual serial pair and generating ground-truth frames with the vendor library's own serialization classes enables deterministic byte-level conformance checks and fault-injection testing of connection recovery without physical drones.

\subsection{Comparative Summary}
Table~\ref{tab:comparison} compares the proposed toolkit with existing MATLAB and classroom small-drone ecosystems. The toolkit occupies a distinct niche: native base-MATLAB control of an actively manufactured classroom drone, accompanied by a published serial protocol specification and a hardware-free verification harness.

\begin{table*}[!t]
  \centering
  \caption{Comparison of MATLAB-Accessible and Classroom Small-Drone Software Ecosystems}
  \label{tab:comparison}
  \footnotesize
  \begin{tabularx}{\textwidth}{>{\raggedright\arraybackslash}p{2.5cm} Y Y Y Y Y Y Y}
    \toprule
    \textbf{Platform / Ecosystem} & \textbf{Hardware Status} & \textbf{MATLAB Integration} & \textbf{Extra Toolboxes / Runtime} & \textbf{Comms Link} & \textbf{Protocol Docs} & \textbf{GUI + Mission Planner} & \textbf{Hardware-Free Verification} \\
    \midrule
    MathWorks Ryze Tello~\cite{mathworks_tello,singh2023} & Discontinued (2023--2024) & Official Add-On & Support package & Wi-Fi (UDP) & Vendor SDK & Script API only & No \\
    MathWorks Parrot~\cite{mathworks_parrot,attias2024} & Discontinued & Official Add-On & Support pkg.\ / Simulink & Bluetooth / Wi-Fi & Vendor SDK & Simulink blocks & Simulation model \\
    Crazyflie 2.0 + 4FLY~\cite{giernacki2017} & Active (open hardware) & Simulator / client & Simulink, external client & 2.4\,GHz Crazyradio & Open firmware & Client + simulator & Flight simulator \\
    Technion ArduPilot~\cite{attias2024} & Custom open-source build & Custom interface & Simulink, MAVLink stack & Wi-Fi (MAVLink) & Standard MAVLink & Simulink GCS & Simulink / ArduPilot SITL \\
    Robolink Official CoDrone EDU~\cite{robolink_codrone} & Active (classroom / ADC) & Explicitly unsupported & Python 3 or Chrome Blockly & USB CDC $\rightarrow$ 2.4\,GHz RF & Undocumented (code only) & Blockly / Python IDE & No \\
    \textbf{This Toolkit} & \textbf{Active (CoDrone EDU)} & \textbf{Native base MATLAB} & \textbf{None (base R2021a+)} & \textbf{USB CDC $\rightarrow$ 2.4\,GHz RF} & \textbf{Yes (Section~\ref{sec:protocol})} & \textbf{Manual GUI + 3-mode planner} & \textbf{Yes (virtual-serial emulator)} \\
    \bottomrule
  \end{tabularx}
\end{table*}

% ============================================================================
\section{Platform and Communication Path}
\label{sec:platform}

\subsection{Specifications}
The CoDrone EDU is a 54.8\,g shrouded quadcopter equipped with forward and downward time-of-flight (ToF) range sensors and an optical-flow position sensor~\cite{robolink_spec_std}. Table~\ref{tab:specs} summarizes the specifications relevant to this work.

\begin{table}[!t]
  \centering
  \caption{CoDrone EDU Specifications, Standard Edition~\cite{robolink_spec_std}}
  \label{tab:specs}
  \footnotesize
  \begin{tabularx}{\columnwidth}{>{\raggedright\arraybackslash}p{2.3cm} Y}
    \toprule
    \textbf{Item} & \textbf{Value} \\
    \midrule
    Mass & 54.8\,g with battery \\
    Dimensions & 138.8 $\times$ 138.5 $\times$ 34.8\,mm \\
    Battery & Single-cell Li-ion, 3.7\,V, 530\,mAh, 20C \\
    Flight / charge time & 7--8\,min; 60\,min \\
    Propulsion & Four coreless DC motors; max speed 2.5\,m/s; payload $< 5$\,g \\
    Range sensors & Time-of-flight, front and bottom, each up to 1.5\,m \\
    Other onboard sensors & Optical-flow sensor, barometer, 3-axis accelerometer, 3-axis gyroscope, temperature sensor, two downward RGB color sensors \\
    Lights & One programmable RGB LED; four non-programmable navigation LEDs \\
    Radio & 2.4\,GHz RF (not Wi-Fi or Bluetooth), Essemi HW2000B transceiver, 50\,m line-of-sight range \\
    Smart Controller & 14.5 $\times$ 6 $\times$ 5.5\,cm, 112\,g without batteries, two AA cells or USB power, micro-USB port, 128 $\times$ 64 pixel LCD \\
    \bottomrule
  \end{tabularx}
\end{table}

Although the serial protocol's \code{Range} packet allocates six directional fields (\code{left}, \code{front}, \code{right}, \code{rear}, \code{top}, and \code{bottom}), the CoDrone EDU hardware carries only front and bottom ToF sensors; the toolkit therefore uses only those two fields.

\subsection{Communication Path}
The host computer never communicates directly with the quadcopter. Instead, the computer connects via USB to the Smart Controller, which enumerates as a USB Communications Device Class (CDC) serial port, and the controller relays packets to and from the drone over its 2.4\,GHz RF link. Every command and telemetry reply traverses this two-hop path. The vendor's Python library identifies the controller by its USB vendor ID, \code{0x0483} (decimal 1155, STMicroelectronics)~\cite{robolink_pypi}.

\subsection{Hardware Editions}
Robolink also produces a JROTC edition of the CoDrone EDU weighing 58.4\,g~\cite{robolink_spec_jrotc}. Unlike the standard edition's Essemi HW2000B transceiver and AA-powered micro-USB controller~\cite{robolink_spec_std}, the JROTC edition uses a Nordic nRF24L01+ radio transceiver and a 119\,g USB-C controller powered by a rechargeable single-cell Li-ion battery~\cite{robolink_spec_jrotc}. Because the two editions employ incompatible radio transceivers, a standard Smart Controller cannot pair with a JROTC-edition drone and vice versa. The driver inspects the controller's model number during the connection handshake and explicitly flags a JROTC-edition controller when no drone responds (Section~\ref{sec:driver_conn}).

% ============================================================================
\section{Serial Protocol}
\label{sec:protocol}

\subsection{Source and Method}
The protocol specification below was recovered by inspecting the source code of Robolink's publicly distributed Python library, \code{codrone-edu}, version 2.8~\cite{robolink_pypi,robolink_py_changelog}---specifically \code{protocol.py} (packet classes), \code{system.py} (enumerations), \code{crc.py} (checksum routine), \code{receiver.py} (frame parser), and \code{drone.py} (connection and command logic). Connection sequences and payload layouts were subsequently cross-checked against version 2.11~\cite{robolink_pypi}. No firmware was disassembled and no USB bus captures were performed; this section therefore documents the protocol as implemented by the vendor library for host interoperability.

\subsection{Physical Link}
The Smart Controller exposes a USB CDC virtual serial port configured at 57,600\,baud, 8 data bits, no parity, and 1 stop bit (the baud rate is nominal over USB CDC). Immediately after opening the port, the driver asserts both DTR and RTS, matching the default behavior of \code{pySerial} used by the vendor library~\cite{pyserial}.

\subsection{Frame Format}
\begin{figure}[!t]
  \centering
  \maybegraphic{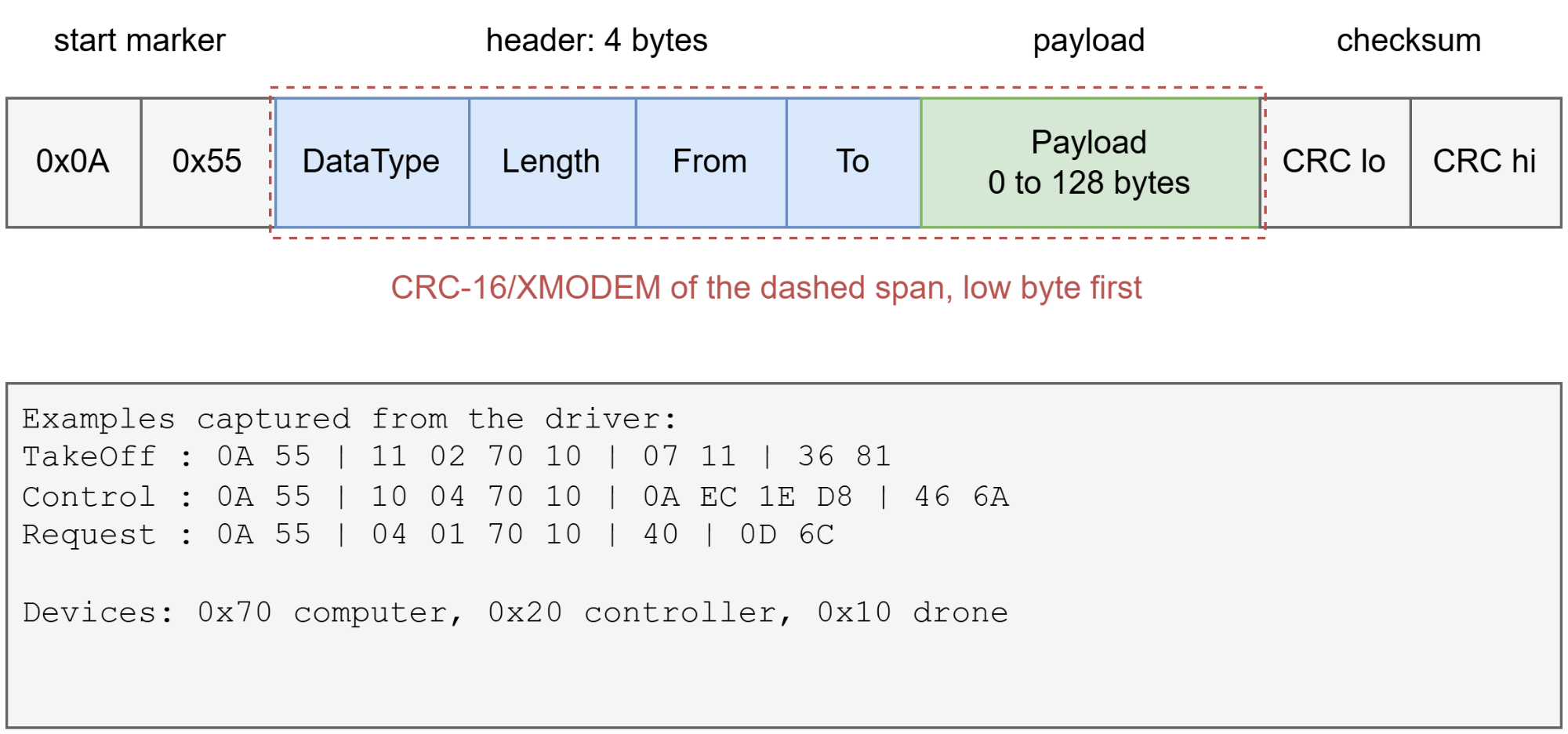}{\columnwidth}{PNG export of \texttt{fig2-frame-format.drawio}}
  \caption{CoDrone EDU binary frame format with three frames captured from the driver (\code{TakeOff}, \code{Control}, and \code{State} request). The CRC-16/XMODEM checksum spans the 4-byte header and $N$-byte payload and is transmitted low byte first. Device addresses: \code{0x70} host computer, \code{0x20} Smart Controller, \code{0x10} drone.}
  \label{fig:frame}
\end{figure}

Every packet uses the binary frame format illustrated in Fig.~\ref{fig:frame}. A frame begins with the two-byte start marker \code{0x0A 0x55}, followed by a four-byte header containing the data type, payload length $N$, source device address (\code{From}), and destination device address (\code{To}). The payload occupies the next $N$ bytes with multi-byte fields encoded in little-endian byte order; receivers reject frames with $N > 128$. A two-byte checksum terminates the frame, giving a total length of $N + 8$ bytes.

\subsection{Checksum}
Frame integrity is protected by CRC-16/XMODEM (polynomial \code{0x1021}, initial value \code{0x0000}, no input or output reflection, no final XOR), computed over the header and payload (bytes 2 through $5 + N$) and appended low byte first. The driver implements this checksum with a standard 256-entry lookup table for polynomial \code{0x1021}, matching the output of the vendor library's \code{crc.py}. Evaluating the routine on the standard ASCII test vector \code{"123456789"} yields \code{0x31C3}, confirming conformance to CRC-16/XMODEM. All example frames in Fig.~\ref{fig:frame} were independently verified against both implementations.

\subsection{Device Addresses}
The protocol defines four device addresses (plus \code{0x00} for \code{None}): \code{0x10} (drone), \code{0x20} (Smart Controller), \code{0x30} (link module, defined but unused), and \code{0x70} (base, i.e., host computer). Relayed packets preserve their original sender address in the \code{From} byte. Replies originating from the drone therefore arrive with \code{From = 0x10} even though they are forwarded by the controller, enabling the connection handshake to distinguish controller responses from drone responses (Section~\ref{sec:driver_conn}).

\subsection{Data Types and Payloads}
The vendor library's \code{DataType} enumeration contains 85 entries, of which the driver defines 29 as constants (Appendix~\ref{app:constants}). Table~\ref{tab:datatypes} lists the data types actively transmitted or decoded by the toolkit, together with their little-endian payload layouts, all verified against \code{codrone-edu} v2.11. Notably, DataType \code{0x10} (\code{Control}) is overloaded by payload length: a 4-byte payload conveys stick deflections (\code{roll}, \code{pitch}, \code{yaw}, \code{throttle}), whereas a 20-byte payload conveys a position-mode command (\code{x}, \code{y}, \code{z}, velocity, heading, and rotational velocity).

The current public driver API exposes \code{State}, \code{Attitude}, \code{Motion}, \code{Range}, and \code{Trim} telemetry (Appendix~\ref{app:api}). Although \code{handlePacket} also caches incoming \code{Altitude} (\code{0x43}) and \code{Flow} (\code{0x46}) payloads internally, public getter methods for barometer/altitude, optical-flow, position (\code{0x42}), temperature, downward RGB color sensors, and controller buttons are not yet implemented.

\begin{table*}[!t]
  \centering
  \caption{Protocol Data Types Transmitted or Read by the Toolkit (All Multi-Byte Fields Are Little-Endian)}
  \label{tab:datatypes}
  \footnotesize
  \begin{tabularx}{\textwidth}{>{\raggedright\arraybackslash}p{3.1cm} >{\raggedright\arraybackslash}p{3.0cm} Y r}
    \toprule
    \textbf{Data Type (Hex)} & \textbf{Direction} & \textbf{Payload Fields} & \textbf{Bytes} \\
    \midrule
    \code{Request} (\code{0x04}) & Host $\rightarrow$ device & Requested data type: \code{uint8} & 1 \\
    \code{Information} (\code{0x07}) & Reply & \code{modeUpdate}: \code{uint8}; \code{modelNumber}: \code{uint32}; \code{version}: 4\,B; \code{year}: \code{uint16}; \code{month}, \code{day}: \code{uint8} & 13 \\
    \code{Control} (\code{0x10}), stick & Host $\rightarrow$ drone & \code{roll}, \code{pitch}, \code{yaw}, \code{throttle}: \code{int8} (nominal $-100$ to $100$) & 4 \\
    \code{Control} (\code{0x10}), position & Host $\rightarrow$ drone & \code{x}, \code{y}, \code{z} (m), \code{velocity} (m/s): \code{float32}; \code{heading} ($^\circ$), \code{rotVel} ($^\circ$/s): \code{int16} & 20 \\
    \code{Command} (\code{0x11}) & Host $\rightarrow$ drone / ctrl. & \code{commandType}: \code{uint8}; \code{option}: \code{uint8} & 2 \\
    \code{LightMode} (\code{0x21}) & Host $\rightarrow$ drone / ctrl. & \code{mode}: \code{uint8}; \code{interval}: \code{uint16} (brightness in Hold mode); \code{r}, \code{g}, \code{b}: \code{uint8} & 6 \\
    \code{State} (\code{0x40}) & Reply & \code{modeSystem}, \code{modeFlight}, \code{modeControlFlight}, \code{modeMovement}, \code{headless}, \code{controlSpeed}, \code{sensorOrientation}, \code{battery} (\%): \code{uint8} each & 8 \\
    \code{Attitude} (\code{0x41}) & Reply & \code{roll}, \code{pitch}, \code{yaw}: \code{int16} ($^\circ$) & 6 \\
    \code{Motion} (\code{0x44}) & Reply & \code{accel} $x,y,z$; \code{gyro} roll, pitch, yaw; \code{angle} roll, pitch, yaw: \code{int16} (raw units) & 18 \\
    \code{Range} (\code{0x45}) & Reply & \code{left}, \code{front}, \code{right}, \code{rear}, \code{top}, \code{bottom}: \code{int16} (mm) & 12 \\
    \code{Trim} (\code{0x52}) & Reply & \code{roll}, \code{pitch}, \code{yaw}, \code{throttle}: \code{int16} & 8 \\
    \code{Buzzer} (\code{0x62}) & Host $\rightarrow$ controller & \code{mode}: \code{uint8}; \code{value}: \code{uint16} (Hz or scale index); \code{time}: \code{uint16} (ms) & 5 \\
    \code{DisplayClear} (\code{0x80}) & Host $\rightarrow$ controller & \code{pixel}: \code{uint8} (\code{1} = white) & 1 \\
    \bottomrule
  \end{tabularx}
\end{table*}

\subsection{Commands}
\code{Command} packets (\code{0x11}) carry a 1-byte \code{commandType} and a 1-byte \code{option}. Table~\ref{tab:commands} lists the commands sent by the toolkit. The driver also declares constants for \code{ModeControlFlight} (\code{0x02}), \code{Headless} (\code{0x03}), \code{ClearBias} (\code{0x05}), \code{ClearTrim} (\code{0x06}), \code{SetDefault} (\code{0x08}), and \code{Link} (\code{0x0B}), though the current applications do not emit them.

\begin{table}[!t]
  \centering
  \caption{Command Packets Transmitted by the Toolkit}
  \label{tab:commands}
  \footnotesize
  \begin{tabularx}{\columnwidth}{>{\raggedright\arraybackslash}p{1.95cm} c Y >{\raggedright\arraybackslash}p{1.95cm}}
    \toprule
    \textbf{Command} & \textbf{Type} & \textbf{Option} & \textbf{Method / Use} \\
    \midrule
    \code{Stop} (motors off) & \code{0x01} & \code{0x00} & \code{emergency\_stop} \\
    \code{ControlSpeed} & \code{0x04} & \code{1}, \code{2}, or \code{3} & \code{speed\_change} \\
    \code{FlightEvent} & \code{0x07} & \code{TakeOff} \code{0x11}, \code{Landing} \code{0x12}, \code{FlipFront} \code{0x14}, \code{FlipRear} \code{0x15}, \code{FlipLeft} \code{0x16}, \code{FlipRight} \code{0x17}, \code{ResetHeading} \code{0xA0} & \code{takeoff}, \code{land}, \code{flip}, \code{reset\_heading} \\
    \code{ModeController} & \code{0x0A} & \code{0x80} (\code{LINK}), to controller (\code{0x20}) & Handshake recovery \\
    \bottomrule
  \end{tabularx}
\end{table}

\subsection{Interaction Model}
\label{sec:interaction}
The toolkit uses synchronous request--response polling: the driver transmits a \code{Request} packet naming a data type, waits 40\,ms for the reply to traverse the USB and RF links, drains incoming bytes, and updates a latest-value cache per data type. Unsolicited telemetry packets are not required. Two architectural consequences follow directly: (1)~every sensor read incurs at least a 40\,ms blocking pause, and (2)~because cached payloads are not timestamped, a dropped reply silently causes the caller to receive the previous cached reading (Section~\ref{sec:lim_arch}).

% ============================================================================
\section{Toolkit Architecture}
\label{sec:arch}

\subsection{Layered Design}
As illustrated in Fig.~\ref{fig:architecture}, the software is organized into four layers: (1)~the \textbf{application layer}, comprising \code{CoDroneApp}, \code{CoDroneMission}, \code{CoDroneDiagnose}, and user scripts; (2)~the \textbf{driver layer}, implemented in a single MATLAB handle class (\code{CoDroneEDU}) that exclusively owns the serial port; (3)~\textbf{base MATLAB \code{serialport}}, introduced in R2019b~\cite{mathworks_serialport}; and (4)~the \textbf{physical hardware} (Smart Controller, 2.4\,GHz RF link, and quadcopter). When launched from \code{CoDroneApp}, \code{CoDroneMission} receives a handle reference to the active \code{CoDroneEDU} object so both interfaces share one serial link.

\subsection{Source Files}
\label{sec:sourcefiles}
The toolkit comprises five plain-text MATLAB files totaling 3,547 lines and 120 functions (Table~\ref{tab:files}). \code{CoDroneEDU.m} defines 78 named constants in a private \code{Constant} property block (including the 256-entry CRC table). Both graphical applications are function-based files whose entire mutable state resides in a single struct (\code{app} or \code{ms}) shared among nested callbacks, avoiding global and persistent variables entirely. The metrics in Table~\ref{tab:files} describe the post-verification version; the initial version evaluated in Section~\ref{sec:verification} differed in \code{CoDroneEDU.m} (1,325 lines), \code{CoDroneApp.m} (1,077 lines), and \code{CoDroneMission.m} (815 lines, 30 functions).

\begin{table}[!t]
  \centering
  \caption{Toolkit Source Files (Corrected Version)}
  \label{tab:files}
  \footnotesize
  \begin{tabularx}{\columnwidth}{>{\raggedright\arraybackslash}p{2.55cm} r r Y}
    \toprule
    \textbf{File} & \textbf{Lines} & \textbf{Funcs} & \textbf{Role} \\
    \midrule
    \code{CoDroneEDU.m} & 1,326 & 54 & Driver: discovery, handshake, framing, CRC, parsing, API \\
    \code{CoDroneApp.m} & 1,080 & 31 & Flight GUI: manual control, telemetry, logging, LEDs \\
    \code{CoDroneMission.m} & 892 & 34 & Planner: text/waypoint/pattern, executor, alt-hold, obstacle, recorder \\
    \code{CoDroneDiagnose.m} & 122 & 1 & Standalone port listing, probing, and connection diagnostic \\
    \code{example\_flight.m} & 127 & 0 & Programmatic flight and sensor-logging demo script \\
    \midrule
    \textbf{Total} & \textbf{3,547} & \textbf{120} & \\
    \bottomrule
  \end{tabularx}
\end{table}

\subsection{Runtime Model and Concurrency}
MATLAB executes UI and timer callbacks sequentially on a single execution thread. A running callback can be preempted only at interruption points specifically \code{drawnow}, \code{figure}, \code{uifigure}, \code{getframe}, \code{waitfor}, or \code{pause}---provided its \code{Interruptible} property is \code{'on'} (the default)~\cite{mathworks_interrupt}. The toolkit schedules four periodic activities (Table~\ref{tab:timers}).

\begin{table}[!t]
  \centering
  \caption{Periodic Runtime Activities Across the Toolkit}
  \label{tab:timers}
  \footnotesize
  \begin{tabularx}{\columnwidth}{Y Y c c}
    \toprule
    \textbf{Activity} & \textbf{Mechanism} & \textbf{Period} & \textbf{Nom.\ Rate} \\
    \midrule
    Manual control (\code{CoDroneApp}) & \code{timer} (\code{fixedRate}) & 0.05\,s & 20\,Hz \\
    Sensor display \& log (\code{CoDroneApp}) & \code{timer} (\code{fixedRate}) & 0.20\,s & 5\,Hz \\
    Background features (\code{CoDroneMission}) & \code{timer} (\code{fixedRate}) & 0.10\,s & 10\,Hz \\
    Mission executor (\code{CoDroneMission}) & Button callback loop (\code{pause(0.05)}) & $\ge 0.05$\,s & $\le 20$\,Hz \\
    \bottomrule
  \end{tabularx}
\end{table}

Because every sensor read invokes \code{pause(0.04)}, callbacks freely interleave across sensor waits. One tick of \code{CoDroneApp}'s sensor timer issues four consecutive requests (\code{State}, \code{Attitude}, \code{Range}, \code{Motion}), spending at least 160\,ms of its 200\,ms period waiting. Likewise, when obstacle avoidance is active in \code{CoDroneMission}, its 10\,Hz feature timer polls \code{get\_range()} (40\,ms wait) to update the front-range indicator---and polls it a second time outside missions (80\,ms total wait within a 100\,ms period). Because none of the timers overrides the default \code{BusyMode} (\code{'drop'}), overdue ticks are skipped when a prior invocation is still active~\cite{mathworks_timer}. Consequently, achieved control and telemetry rates under combined load sit below nominal rates and must be characterized empirically (Section~\ref{sec:eval_plan}).

\subsection{Command and Sensor Paths}
A manual control packet flows as follows: (1)~\code{controlLoop} polls keyboard and optional gamepad state to form target stick values; (2)~targets are scaled by the speed preset and ramped toward their setpoints; (3)~\code{sendControl} passes the four signed bytes to \code{transferPacket}, assembling the 12-byte \code{Control} frame (2~start + 4~header + 4~payload + 2~CRC); and (4)~\code{write} transmits the frame in a single call.

A sensor read (e.g., \code{get\_range}) follows five steps: (1)~transmit a 9-byte \code{Request} frame for \code{Range}; (2)~\code{pause(0.04)}; (3)~\code{drainSerial} reads all available bytes into \code{rxBuf}; (4)~\code{parseBuffer} validates frames and refreshes cached payloads; and (5)~the getter unpacks and returns the cached bytes (six \code{int16} distances in millimeters).

\subsection{Window and Resource Lifecycle}
Each GUI window carries a unique \code{Tag} (\code{'CoDroneApp'} or \code{'CoDroneMission'}). Re-launching an already open window raises the existing instance instead of creating a duplicate that would contend for the serial port. At startup, any orphaned timers left behind by an abnormal close are located via \code{timerfindall} by tag and deleted, releasing their handles to the serial port. Both figures set \code{HandleVisibility} to \code{'callback'} to work around a MATLAB \code{ButtonMotion} listener warning on toolbar-less figures; as a side effect, \code{close all} ignores these windows while \code{close all hidden} closes them. Failed connections close half-open ports immediately, and disconnecting or closing \code{CoDroneApp} automatically closes \code{CoDroneMission}.

\subsection{Software and Hardware Requirements}
\label{sec:requirements}
The toolkit requires only base MATLAB and no paid toolboxes. As distributed, it requires \textbf{MATLAB R2021a or later} because \code{CoDroneApp.m} (line~534) and \code{example\_flight.m} (line~20) instantiate the driver with the \code{Name=Value} call syntax (\code{CoDroneEDU(Verbose=false)}) introduced in R2021a~\cite{mathworks_r2021a}. Changing those two calls to comma-separated form (\code{CoDroneEDU('Verbose', false)}) lowers the requirement to \textbf{R2019b}, which introduced \code{serialport}, \code{arguments} validation blocks, and \code{0x} hexadecimal literals~\cite{mathworks_serialport}. Optional gamepad support requires Simulink 3D Animation. USB vendor ID lookup uses the Windows Registry (\code{winqueryreg}) on Windows, \code{sysfs} reads on Linux, and a port-name heuristic on macOS (untested on hardware). The hardware requirement is a CoDrone EDU, its Smart Controller, and a data-capable USB cable.

Base MATLAB facilities used include \code{serialport} and \code{serialportlist}, \code{classdef} handle classes with \code{arguments} blocks, \code{timer}, classic graphics (\code{figure}, \code{uipanel}, \code{uicontrol}, \code{axes}), \code{containers.Map}, \code{typecast}, \code{regexp}, \code{onCleanup}, \code{winqueryreg}/\code{fileread}, and \code{struct2table}/\code{writetable}/\code{save}.

% ============================================================================
\section{Driver Design}
\label{sec:driver}

This section summarizes the design choices in \code{CoDroneEDU.m}, their rationale, and their trade-offs. Appendix~\ref{app:api} lists the driver's public interface and a minimal flight script (Listing~\ref{lst:minimal}).

\subsection{Native Implementation Rationale and Constant Tables}
A native MATLAB serial driver was chosen over bridging to \code{codrone-edu} via \code{pyenv}~\cite{mathworks_pyenv} to eliminate Python installation and environment configuration in classroom laboratories, remove cross-language object conversion, and avoid threading conflicts with the Python library's background receive thread. The trade-off is ongoing maintenance: protocol updates from Robolink must be ported manually.

All 78 protocol constants start bytes, device addresses, data types, command types, flight events, flight modes, buzzer and LED modes, controller USB VID, and the CRC-16 lookup table are centralized in a single private \code{Constant} block so each value can be audited line by line against the vendor source while a single class instance owns the serial port.

\subsection{Packet Framing, Receive Resynchronization, and Polling}
\subsubsection*{Transmit path}
\code{transferPacket(dataType, toDevice, payload)} constructs \code{[0x0A, 0x55, header, payload, crcLo, crcHi]} and sends the entire frame in one \code{write} call. When \code{Verbose=true}, every outgoing frame is printed in hexadecimal.

\subsubsection*{Receive path and resynchronization}
\code{drainSerial} appends all waiting bytes to \code{rxBuf}, and \code{parseBuffer} scans the buffer as follows:
\begin{enumerate}
  \item Locate the start marker \code{0x0A 0x55}.
  \item Reject headers whose declared payload length exceeds 128 bytes (matching the vendor receiver's upper bound) by advancing one byte.
  \item Break and wait for additional bytes if fewer than $N + 8$ bytes remain in \code{rxBuf}.
  \item Compute CRC-16/XMODEM over the header and payload; on a mismatch, increment \code{crcErrors}, \textbf{advance by one byte}, and continue scanning.
  \item For valid frames, update receive counters (\code{bytes}, \code{frames}, \code{fromDrone}, \code{fromController}, \code{stateFrames}), dispatch the payload to \code{handlePacket}, and advance past the frame.
\end{enumerate}

Advancing by a single byte on checksum failure (Step~4) replaced an earlier design that skipped the entire claimed frame length which could discard a genuine packet embedded immediately after a spurious \code{0x0A 0x55} byte pair. The per-source frame counters provide the evidence required by the handshake to diagnose which hardware layer failed to reply.

\subsubsection*{Polling model}
Synchronous request--wait--read polling (\code{pause(0.04)} inside each getter) was chosen over asynchronous serial byte-available callbacks to keep execution order deterministic under MATLAB's single-threaded callback model, accepting a 40\,ms floor per sensor read and un-timestamped caching as trade-offs (Section~\ref{sec:interaction}).

\subsection{Port Discovery, Connection Handshake, and LINK-Mode Recovery}
\label{sec:driver_conn}
\subsubsection*{Port discovery}
An early version of the toolkit opened the first available serial port. On a desktop PC equipped with auxiliary serial interfaces (e.g., built-in \code{COM1}, Intel AMT serial-over-LAN, or Bluetooth ports), Windows opened a non-controller port without error and the driver falsely warned that the drone was not responding. Comparing with \code{codrone-edu} revealed that the vendor library filters ports by the controller's STMicroelectronics USB vendor ID (\code{0x0483})~\cite{robolink_pypi}.

\code{CoDroneEDU.findPorts()} now reads USB IDs and driver metadata across operating systems (Table~\ref{tab:ports}) and ranks ports in priority order: CoDrone controllers (\code{VID = 0x0483}) first, other USB serial ports second, and remaining ports last (preferring \code{/dev/cu.*} over \code{/dev/tty.*} on macOS). When \code{connect()} is called without a port argument, \code{detectController()} selects the first free \code{0x0483} port, falling back to the sole free port if only one exists, then to the first free generic USB serial port, or otherwise raises an error naming either a busy controller port or the candidate port list.

\begin{table}[!t]
  \centering
  \caption{Operating-System Mechanisms for Serial Port Identification in \code{findPorts()}}
  \label{tab:ports}
  \footnotesize
  \begin{tabularx}{\columnwidth}{>{\raggedright\arraybackslash}p{1.35cm} Y}
    \toprule
    \textbf{OS} & \textbf{Source of Port and USB Metadata} \\
    \midrule
    Windows & Registry: \code{Services\textbackslash usbser\textbackslash Enum} lists USB CDC devices and \code{Enum\textbackslash<instance>\textbackslash Device Parameters\textbackslash PortName} maps VID/PID to COM names; \code{HARDWARE\textbackslash DEVICEMAP\textbackslash SERIALCOMM} classifies Bluetooth, built-in, and adapter drivers \\
    Linux & \code{sysfs} \code{idVendor} and \code{idProduct} under \code{/sys/class/tty/ttyACM*/device/../} \\
    macOS & Port-name heuristic (\code{usbmodem} treated as USB serial; \code{/dev/cu.*} ranked ahead of \code{/dev/tty.*}; untested on hardware) \\
    \bottomrule
  \end{tabularx}
\end{table}

\subsubsection*{Port opening and handshake}
\begin{figure}[!t]
  \centering
  \maybegraphic{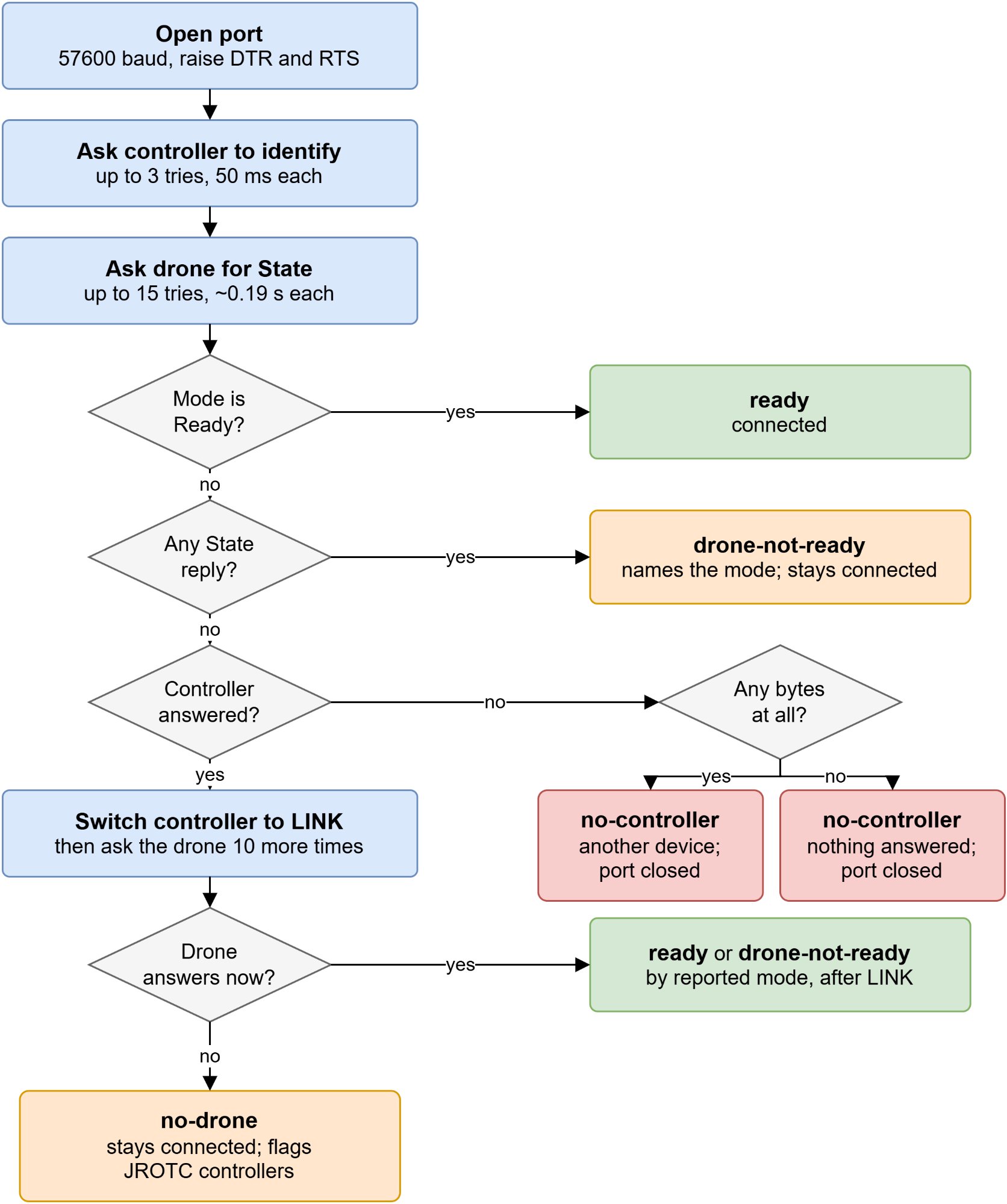}{\columnwidth}{Connection handshake diagram}
  \caption{Connection handshake state flow. Each branch maps observed controller and drone traffic to a verdict code and actionable user message.}
  \label{fig:handshake}
\end{figure}

\code{openPort} opens the serial port at 57,600\,baud, asserts DTR and RTS (matching \code{pySerial}~\cite{pyserial}, as some USB CDC configurations suppress transmission until DTR is raised), flushes buffers, and reports port-in-use conflicts clearly. \code{handshake()} then executes five stages (Fig.~\ref{fig:handshake}):
\begin{enumerate}
  \item Query the controller (\code{0x20}) with \code{Information} requests (up to 3 attempts, 50\,ms apart).
  \item Poll the drone (\code{0x10}) for \code{State} packets (up to 15 attempts, $\sim$0.19\,s each, compared with 10 attempts in \code{codrone-edu}).
  \item \textbf{Conditional \code{LINK}-mode recovery:} If the controller answered (\code{fromController > 0}) while the drone remained silent (\code{stateFrames == 0}), send \code{Command(ModeController = 0x0A, LINK = 0x80)} to the controller, wait 0.3\,s, and poll the drone up to 10 additional times. Whereas Robolink's web library forces \code{LINK} mode on every connection and its desktop Python library never sends it, this conditional strategy leaves working controllers untouched while recovering controllers left out of relay mode.
  \item If the drone answered, issue one \code{Information} request to the drone to read its \code{DroneModel}.
  \item Classify the outcome into one of four programmatic \code{LinkStatus} codes covering six distinct user-facing diagnostic messages (Table~\ref{tab:verdicts}).
\end{enumerate}

\begin{table*}[!t]
  \centering
  \caption{Programmatic Verdict Codes (\code{LinkStatus}) and Diagnostic Outcomes Produced by \code{verdictFor()}}
  \label{tab:verdicts}
  \footnotesize
  \begin{tabularx}{\textwidth}{>{\raggedright\arraybackslash}p{2.55cm} Y Y}
    \toprule
    \textbf{Verdict Code} & \textbf{Diagnostic Condition} & \textbf{Driver Action and Guidance} \\
    \midrule
    \code{ready} & Drone answers with \code{modeFlight = Ready} (\code{0x10}) & Keeps link open; transmits zero control packet \\
    \code{drone-not-ready} & Drone answers in another flight mode (e.g., \code{Accident}, \code{Error}) & Keeps link open; warns and names the reported flight mode \\
    \code{no-drone} & Controller answers, drone silent & Keeps link open (drone may be powered on afterwards); checks \code{ControllerModel} upper 16 bits (\code{0x000C}) to flag JROTC-edition controller mismatch \\
    \code{no-controller} & Non-CoDrone bytes received (\code{bytes > 0}, \code{frames == 0}) & Closes port; raises error identifying another device and naming the detected controller port if present \\
    \code{no-controller} & Silent port carrying controller VID (\code{0x0483}) & Closes port; raises error instructing user to unplug and power-cycle the controller \\
    \code{no-controller} & Silent non-controller or unidentified port & Closes port; raises error advising another port or \code{CoDroneDiagnose} \\
    \bottomrule
  \end{tabularx}
\end{table*}

\subsubsection*{Safe closing}
\code{close()} sends a zero-control packet only if the port was verified as a CoDrone link (\code{IsConnected \&\& \textasciitilde strcmp(LinkStatus, 'closed')}), preventing unsolicited writes to unrelated serial devices. It is idempotent and safe after failed connection attempts.

\subsection{Comparison with the Vendor Python Library}
Table~\ref{tab:vendor_diff} summarizes intentional and remaining behavioral differences relative to \code{codrone-edu} v2.11. Notably, the toolkit does not reset speed level, control mode, or headless mode upon connecting; a drone left in headless mode by external software retains that mode (Robolink's Blockly environment began enforcing \code{Position} control and \code{Headless = Off} on every connection in v4.7.0, September 2026~\cite{robolink_blockly_changelog}).

\begin{table*}[!t]
  \centering
  \caption{Behavioral Comparison Between the MATLAB Toolkit and \code{codrone-edu} v2.11}
  \label{tab:vendor_diff}
  \footnotesize
  \begin{tabularx}{\textwidth}{>{\raggedright\arraybackslash}p{2.55cm} Y Y}
    \toprule
    \textbf{Operation} & \textbf{MATLAB Toolkit} & \textbf{Vendor Library (\code{codrone-edu} v2.11)} \\
    \midrule
    Connection & USB VID discovery; controller + drone identification; 4 verdicts / 6 outcomes; conditional \code{LINK} retry; DTR/RTS asserted & USB VID discovery; up to 10 \code{State} requests; resets speed level 2, \code{Position} mode, and \code{Headless} off \\
    Drone LED & \code{LightMode} (\code{0x21}): sets active body color & \code{LightDefault} (\code{0x23}): sets default body color \\
    Flip & Sends flip regardless of battery charge & Refuses below 50\% battery and sounds warning tone \\
    Buzzer & Single packet containing duration & Sends tone packet, waits, then sends mute packet \\
    Take-off / landing & Polls \code{State} up to $\sim$5.7\,s (\code{Flight}) or $\sim$7.6\,s (\code{Ready}); returns without error on timeout & \code{takeoff} blocks $\ge 4$\,s and re-transmits \code{TakeOff} if needed \\
    \bottomrule
  \end{tabularx}
\end{table*}

% ============================================================================
\section{Applications}
\label{sec:apps}

\begin{figure}[!t]
  \centering
  \maybegraphic{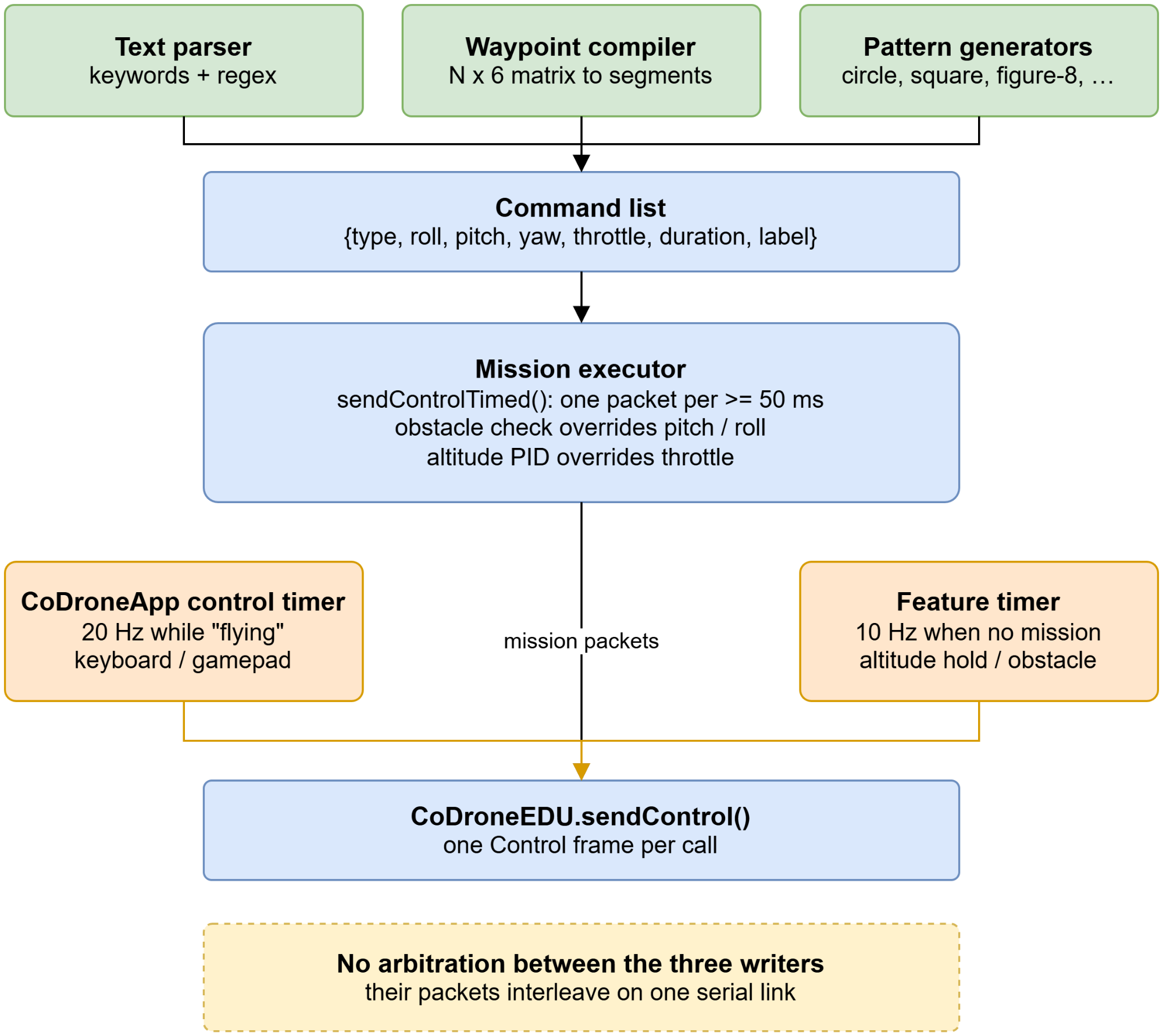}{\columnwidth}{PNG export of \texttt{fig4-mission-pipeline.drawio}}
  \caption{Mission compilation pipeline and control-channel paths. Constrained English text, waypoints, and parametric patterns compile into one command-struct list executed by \code{executeMission}. The flight interface's 20\,Hz control timer, the mission executor, and the planner's 10\,Hz feature timer each invoke \code{sendControl} without a central arbiter (Section~\ref{sec:lim_arch}).}
  \label{fig:pipeline}
\end{figure}

Three applications are packaged with \code{CoDroneEDU}: a manual flight interface (\code{CoDroneApp}, Section~\ref{sec:app_flight}), a multi-mode mission planner (\code{CoDroneMission}, Section~\ref{sec:app_mission}), and a connection diagnostic (\code{CoDroneDiagnose}, Section~\ref{sec:app_diag}). Fig.~\ref{fig:pipeline} illustrates the unified mission pipeline and how control packets from the flight interface, mission executor, and background feature loop converge on \code{sendControl}.

\subsection{Flight Interface (\code{CoDroneApp})}
\label{sec:app_flight}
\subsubsection*{Graphics framework}
\code{CoDroneApp} is built exclusively with classic MATLAB graphics (\code{figure}, \code{uipanel}, \code{uicontrol}, \code{axes}) rather than App Designer. This keeps the entire application in one plain-text file free of toolbox dependencies and compatible with older MATLAB releases, at the cost of a fixed 1100 $\times$ 680 pixel layout.

\subsubsection*{Control loop (20\,Hz nominal)}
Every 50\,ms, \code{controlLoop} performs six steps: (1)~if gamepad input is uncommented (\code{sim3d.io.Joystick(1)} on R2023a+ or \code{vrjoystick(1)} on older releases with Simulink 3D Animation), reads axes with a 0.15 dead zone and rescales; (2)~reads held keys from a \code{containers.Map} updated by window-level callbacks (\code{WindowKeyPressFcn}/\code{WindowKeyReleaseFcn}), which remain active even after clicking UI buttons; (3)~selects the gamepad over keyboard \textbf{independently per axis} whenever $|\text{gamepad}| > 5$; (4)~scales targets by the active speed preset (\code{0.4}, \code{0.7}, or \code{1.0}); (5)~ramps each axis toward its target by at most 12 units per tick ($\sim$0.45\,s to reach full deflection of 100 units at the Fast preset); and (6)~transmits a \code{Control} packet only while \code{app.flying} is \code{true}. Changing the speed preset also sends the firmware \code{ControlSpeed} command (levels 1--3), so host-side scaling and firmware speed limits multiply.

\subsubsection*{Sensor loop (5\,Hz nominal), displays, and logging}
\begin{figure*}[!t]
  \centering
  \maybegraphic{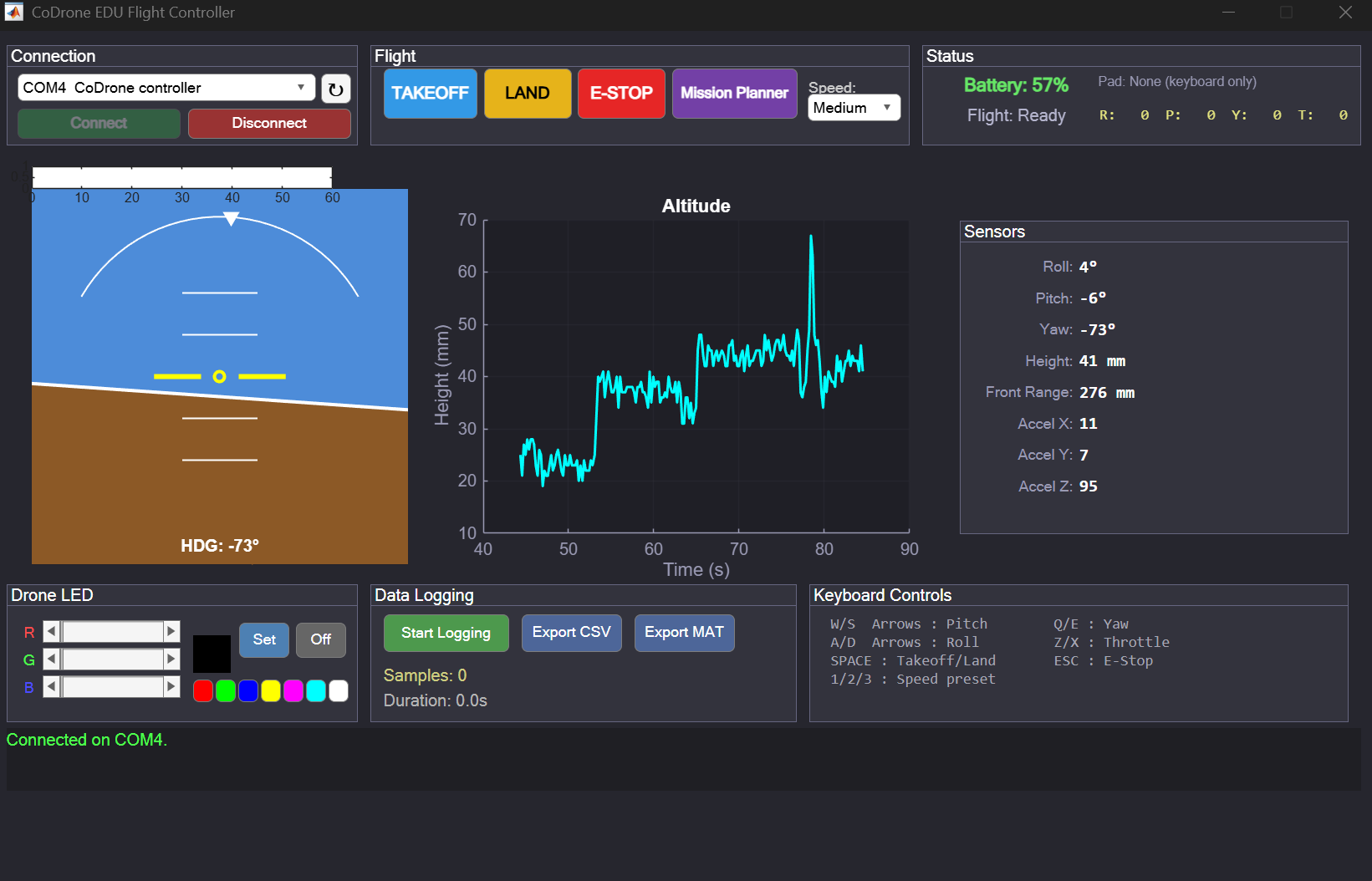}{\textwidth}{Screenshot of \texttt{CoDroneApp} connected during flight}
  \caption{Flight interface (\code{CoDroneApp}). The screenshot shows the connection panel, flight controls, status panel, artificial horizon, scrolling altitude plot, sensor readouts, LED panel, and logging controls.}
  \label{fig:gui_flight}
\end{figure*}

Every 200\,ms, \code{sensorLoop} polls \code{State}, \code{Attitude}, \code{Range}, and \code{Motion}, updating: a color-coded battery indicator (green $> 30\%$, yellow $> 15\%$, red $\le 15\%$) and bar; the flight-mode label; eight numeric sensor readouts; an artificial horizon (sky/ground polygons rotated by roll clamped to $\pm 60^\circ$ and shifted vertically by $0.8 \times \text{pitch}/45$ with pitch clamped to $\pm 45^\circ$, plus roll pointer and heading text); and a 200-sample scrolling bottom-range altitude plot. An RGB LED panel provides channel sliders, a live swatch, and seven color presets (sent at brightness 255). When logging is toggled on, each sensor tick appends a 14-field record, elapsed time, battery, attitude (roll, pitch, yaw), bottom height, front range, raw 3-axis accelerometer readings, and \code{CoDroneApp}'s four manual control outputs---exportable to CSV or MAT format. Table~\ref{tab:inputs} summarizes the input bindings, and Fig.~\ref{fig:gui_flight} shows the interface.

\begin{table}[!t]
  \centering
  \caption{Input Mapping in \code{CoDroneApp}}
  \label{tab:inputs}
  \footnotesize
  \begin{tabularx}{\columnwidth}{>{\raggedright\arraybackslash}p{2.9cm} Y}
    \toprule
    \textbf{Input} & \textbf{Action} \\
    \midrule
    \code{W}/\code{S} or $\uparrow$/$\downarrow$ & Pitch forward / backward \\
    \code{A}/\code{D} or $\leftarrow$/$\rightarrow$ & Roll left / right \\
    \code{Q}/\code{E} & Yaw left / right \\
    \code{Z}/\code{X} & Throttle down / up \\
    \code{Space} & Toggle take-off / land \\
    \code{Esc} & Emergency stop (motors off) \\
    \code{1}/\code{2}/\code{3} & Speed preset (Slow / Medium / Fast) \\
    Gamepad (off by default) & Axes 1--2: roll, pitch; Axes 3--4: yaw, throttle; Buttons 1--3: take-off, land, E-stop \\
    \bottomrule
  \end{tabularx}
\end{table}

\subsection{Mission Planner (\code{CoDroneMission})}
\label{sec:app_mission}
\subsubsection*{Unified command representation}
All three mission authoring modes compile into a cell array of structs carrying \code{type} (\code{'control'}, \code{'takeoff'}, \code{'land'}, \code{'estop'}, \code{'flip'}, or \code{'reject'}), stick values (\code{roll}, \code{pitch}, \code{yaw}, \code{throttle}), \code{duration}, \code{label}, and (for flips) \code{dir}. A single executor (\code{executeMission}) processes every list, ensuring consistent abort handling, rejection enforcement, obstacle avoidance, altitude hold, and command recording (Fig.~\ref{fig:pipeline}).

\subsubsection*{Constrained-English text parser}
Rather than relying on an external LLM~\cite{vemprala2024}, \code{parseNaturalLanguage} uses deterministic, offline regular-expression rules so parsing has zero latency, requires no network access, and strictly rejects unrecognized phrasing. Input text is lower-cased and mapped through a number-word table covering one through ten, fifteen, tens (twenty to ninety), forty-five, one hundred, 180/270/360, ``half a'' (0.5), and ``\code{<n>} and a half.'' The string is split on commas, semicolons, \code{\textbackslash n} (in direct string calls; note that \code{onParse} joins multi-line GUI edit-box cell arrays with spaces), ``then,'' and ``and'' when followed by a command verb (preserving diagonal phrases such as ``fly forward and right 2s''). Every clause is then evaluated against an ordered 11-rule chain (Table~\ref{tab:parser_rules}) using MATLAB's whole-word anchors (\code{\textbackslash<} and \code{\textbackslash>}), preventing substring collisions (``landing'' vs.\ ``land,'' ``return'' vs.\ ``turn'').

\begin{table*}[!t]
  \centering
  \caption{Constrained-English Text Parser Rules in Order of Precedence (Whole-Word Matching)}
  \label{tab:parser_rules}
  \footnotesize
  \begin{tabularx}{\textwidth}{c Y Y}
    \toprule
    \textbf{Order} & \textbf{Rule Pattern} & \textbf{Compiled Command} \\
    \midrule
    0 & Number followed by distance unit (\code{mm}, \code{cm}, \code{m}, \code{km}, \code{in}, \code{ft}, \code{yd}) or \code{min}/\code{hour}; or adjacent numbers (e.g., unlisted compound ``twenty-five'') & \code{reject} (with reason) \\
    1 & ``land'' & \code{land} \\
    2 & ``takeoff'', ``take off'', or ``take-off'' & \code{takeoff} \\
    3 & ``emergency'', or exact string ``stop'' & \code{estop} (motors off) \\
    4 & ``flip'', ``flips'', or ``flipping'' & \code{flip} (\code{rear} for back/backward/rear, \code{left}, \code{right}; default \code{front}) \\
    5 & ``spin around'', or ``spin'' without ``turn'' & Yaw $\pm 80$ for 3.5\,s \\
    6 & Starts with ``hover''/``stay'' (or \code{-ing}), or contains ``wait''/``waiting'' & Hover (default 2\,s) \\
    7 & ``turn''/``rotate'' (and inflections), or starts with ``yaw'' & With angle (or ``turn around'' = $180^\circ$): yaw $\pm 80$ for $\max(0.3,\; 1.25 \times \text{deg}/100)$\,s; otherwise yaw $\pm 60$ for duration (default 1\,s) \\
    8 & Forward/ahead or back(ward) followed by left/right & Diagonal move (both roll and pitch at given power and duration) \\
    9 & Single direction words (forward/ahead, backward/back, strafe right/left, right, left, up/climb/ascend/higher, down/descend/lower) & Single-axis move (default power 50, duration 1.5\,s) \\
    10 & No rule matched & \code{reject} (\code{no action or direction recognized}) \\
    \bottomrule
  \end{tabularx}
\end{table*}

In Rules~5 and~7, yaw sign is negative for ``left,'' ``counterclockwise,'' ``anticlockwise,'' or ``ccw,'' and positive otherwise. Numeric modifiers are extracted with whole-word unit boundaries:
\begin{itemize}
  \item \emph{Duration:} {\footnotesize\code{(\textbackslash d+\textbackslash.?\textbackslash d*)\textbackslash s*(?:milliseconds?|\allowbreak msecs?|\allowbreak ms)\textbackslash>}} (checked first), then {\footnotesize\code{(\textbackslash d+\textbackslash.?\textbackslash d*)\textbackslash s*(?:seconds?|\allowbreak secs?|\allowbreak s)\textbackslash>}}.
  \item \emph{Angle:} {\footnotesize\code{(\textbackslash d+\textbackslash.?\textbackslash d*)\textbackslash s*(?:(?:degrees?|\allowbreak deg)\textbackslash>|\allowbreak \textdegree)}}.
  \item \emph{Power:} {\footnotesize\code{\textbackslash<(?:at|power|speed)\textbackslash s+(\textbackslash d+)}}, clamped to $[10, 100]$.
\end{itemize}

Rule~7 assumes a yaw command of 80 rotates the drone at roughly $80^\circ/\text{s}$; this scale factor has not yet been calibrated on hardware (Section~\ref{sec:eval_plan}), and under the same assumption Rule~5's 3.5\,s spin corresponds to $\sim 280^\circ$ rather than a full turn. In Rule~3, bare ``stop'' cuts the motors as documented in the in-app reference; because ``then'' now splits commands, ``fly forward 2s then stop'' cuts the motors mid-air (Section~\ref{sec:lim_arch}).

\subsubsection*{Waypoint editor}
An interactive $[-5, +5] \times [-5, +5]$ grid snaps clicks to increments of 0.5 (left-click adds a waypoint; right-click removes the nearest waypoint within distance $< 0.8$). Waypoints are stored in an $N \times 6$ matrix \code{[x, y, yawDeg, rollPower, yawDur, rollDur]}, initialized to \code{[x, y, 0, 0, 1, 0.5]}. Each waypoint compiles to up to three open-loop control commands: (1)~an optional pre-move yaw at $\pm 80$ lasting \code{yawDur} if positive (otherwise derived from \code{yawDeg}); (2)~an optional pre-move roll at \code{rollPower} for \code{rollDur}; and (3)~a translation along the unit displacement vector scaled by power (default 40) for $\text{segTime} \times \text{distance}/2$\,s (default \code{segTime} = 1.5\,s). Because the default \code{yawDur = 1}\,s takes precedence over \code{yawDeg} and yaw power is fixed at 80, the yaw angle currently selects only direction, and subsequent translations act in the drone's rotated body frame rather than the grid frame.

\subsubsection*{Parametric patterns}
Six open-loop tilt-command patterns are provided (Table~\ref{tab:patterns}), parameterized by size $S$ (default 40) and total duration $T$ (default 6\,s), with each step lasting $T / N_{\text{steps}}$. Patterns do not prepend a take-off step (contrary to an outdated on-screen hint in the UI).

\begin{table}[!t]
  \centering
  \caption{Parametric Flight Patterns in \code{CoDroneMission}}
  \label{tab:patterns}
  \footnotesize
  \begin{tabularx}{\columnwidth}{>{\raggedright\arraybackslash}p{1.35cm} r Y}
    \toprule
    \textbf{Pattern} & \textbf{Steps} & \textbf{Commanded \code{(roll, pitch)} at Step $k$} \\
    \midrule
    Circle & 24 & $(S\cos\theta,\; S\sin\theta)$, $\theta = 2\pi k/24$ \\
    Square & 4 & $(0, S),\; (S, 0),\; (0, -S),\; (-S, 0)$ \\
    Figure-8 & 32 & $(S\sin\theta,\; S\sin 2\theta)$, $\theta = 2\pi k/32$ (Lissajous) \\
    Spiral & 30 & $((Sk/30)\cos\theta,\; (Sk/30)\sin\theta)$, $\theta = 3\pi k/30$ (1.5 turns) \\
    Triangle & 3 & $(0, S),\; (S, -S),\; (-S, 0)$ (right isosceles) \\
    Zigzag & 6 & $((-1)^k S,\; 0.6 S)$ \\
    \bottomrule
  \end{tabularx}
\end{table}

\subsubsection*{Executor}
\code{executeMission} refuses to execute any queue containing a \code{'reject'} item and displays the first \code{NOT UNDERSTOOD} explanation in the status bar. Otherwise it steps through the queue sequentially: \code{'control'} steps transmit packets in a loop with \code{pause(0.05)} until the wall-clock duration expires; \code{'takeoff'}, \code{'land'}, and \code{'flip'} block until the driver returns (flips add a 2\,s settle pause); and \code{'estop'} cuts the motors and terminates immediately. The abort flag is polled every pass and between commands (50--130\,ms latency during isolated control steps, though blocked during take-off, landing, and flips). Zero controls are sent upon normal or aborted exit.

\subsubsection*{Altitude hold}
Host-side altitude hold implements a discrete-time PID controller on the bottom ToF range reading $h_k$ (mm) against target height $h_{\mathrm{ref}}$ (default 500\,mm):
\begin{align}
  e_k &= h_{\mathrm{ref}} - h_k \label{eq:pid_err} \\
  I_k &= \mathrm{clip}\!\left(I_{k-1} + e_k \Delta t,\; -500,\; 500\right) \label{eq:pid_int} \\
  u_k &= \mathrm{clip}\!\Bigl(\mathrm{round}\!\Bigl(K_p e_k + K_i I_k \notag \\
      &\qquad\quad + K_d \frac{e_k - e_{k-1}}{\Delta t}\Bigr),\; -60,\; 60\Bigr) \label{eq:pid_out}
\end{align}
Default gains are $K_p = 0.12$, $K_i = 0.005$, and $K_d = 0.08$, with a hardcoded sample interval $\Delta t = 0.1\,\text{s}$. Output $u_k$ (throttle units) replaces the throttle channel during missions and runs inside the 10\,Hz \code{featureLoop} otherwise, sharing one persistent controller state across both contexts. Three control-engineering caveats apply: (1)~initializing $e_0 = 0$ on enable creates a single-step derivative kick if $h_1 \neq h_{\mathrm{ref}}$; (2)~hardcoding $\Delta t = 0.1\,\text{s}$ while actual mission pass intervals vary ($\ge 90$ to $\ge 130\,\text{ms}$) alters effective $K_i$ and $K_d$ gains across configurations; and (3)~the ToF reading is not tilt-compensated and saturates near 1.5\,m.

\subsubsection*{Obstacle avoidance}
When front ToF range drops below a configurable threshold (default 300\,mm) while forward pitch is commanded during a mission, the executor applies one of three actions: \textbf{Stop} (zero pitch), \textbf{Dodge} (zero pitch, roll $+40$), or \textbf{Reverse} (negate pitch). Only the front sensor is checked, with no hysteresis or reading-age check. Outside missions, \code{featureLoop} ignores the dropdown action and transmits \code{(0, 0, 0, tOut)} whenever an obstacle is within range (retaining \code{tOut} from altitude hold if active, and emitting two back-to-back packets if both features fire simultaneously); during manual flight in \code{CoDroneApp}, these packets compete with the pilot's 20\,Hz commands (Section~\ref{sec:lim_arch}).

\subsubsection*{Flight recorder}
In-memory recording logs \code{(time, roll, pitch, yaw, throttle)} on every mission-executor pass. Outside a running mission, \code{featureLoop} reaches \code{recordSample} only when altitude hold or obstacle avoidance is enabled and records \code{(0, 0, 0, tOut)} it does not capture manual stick inputs from \code{CoDroneApp}. Replay ignores recorded timestamps and plays back samples at fixed 50\,ms intervals, so missions recorded with background features active replay faster than flown.

\subsubsection*{Command rate}
Table~\ref{tab:rates} lists the \textbf{isolated} minimum packet interval of \code{sendControlTimed} derived purely from its internal waits (one 40\,ms \code{get\_range()} call per active feature plus \code{pause(0.05)}). In normal operation with \code{CoDroneApp} open, two additional concurrent polling paths preempt \code{sendControlTimed} via \code{pause}: \code{CoDroneApp}'s 5\,Hz \code{sensorLoop} ($\ge 160\,\text{ms}$ per tick) and \code{CoDroneMission}'s 10\,Hz \code{featureLoop} (whose front-range readout update calls \code{get\_range()} even while \code{ms.running} is \code{true}). Actual achieved packet rates are scheduled for hardware measurement (Section~\ref{sec:eval_plan}).

\begin{table}[!t]
  \centering
  \caption{Isolated Minimum Packet Interval of the Mission Executor (\code{sendControlTimed}), Excluding Concurrent Preemption from \code{sensorLoop} and \code{featureLoop}}
  \label{tab:rates}
  \footnotesize
  \begin{tabularx}{\columnwidth}{Y c c c}
    \toprule
    \textbf{Active Features} & \textbf{Waits / Pass} & \textbf{Min.\ Int.} & \textbf{Max.\ Rate} \\
    \midrule
    None & 50\,ms & $\ge 50$\,ms & $\le 20$\,Hz \\
    Obstacle \emph{or} alt.\ hold & $40 + 50$\,ms & $\ge 90$\,ms & $\le 11.1$\,Hz \\
    Both active & $40 + 40 + 50$\,ms & $\ge 130$\,ms & $\le 7.7$\,Hz \\
    \bottomrule
  \end{tabularx}
\end{table}

\begin{figure*}[!t]
  \centering
  \maybegraphic{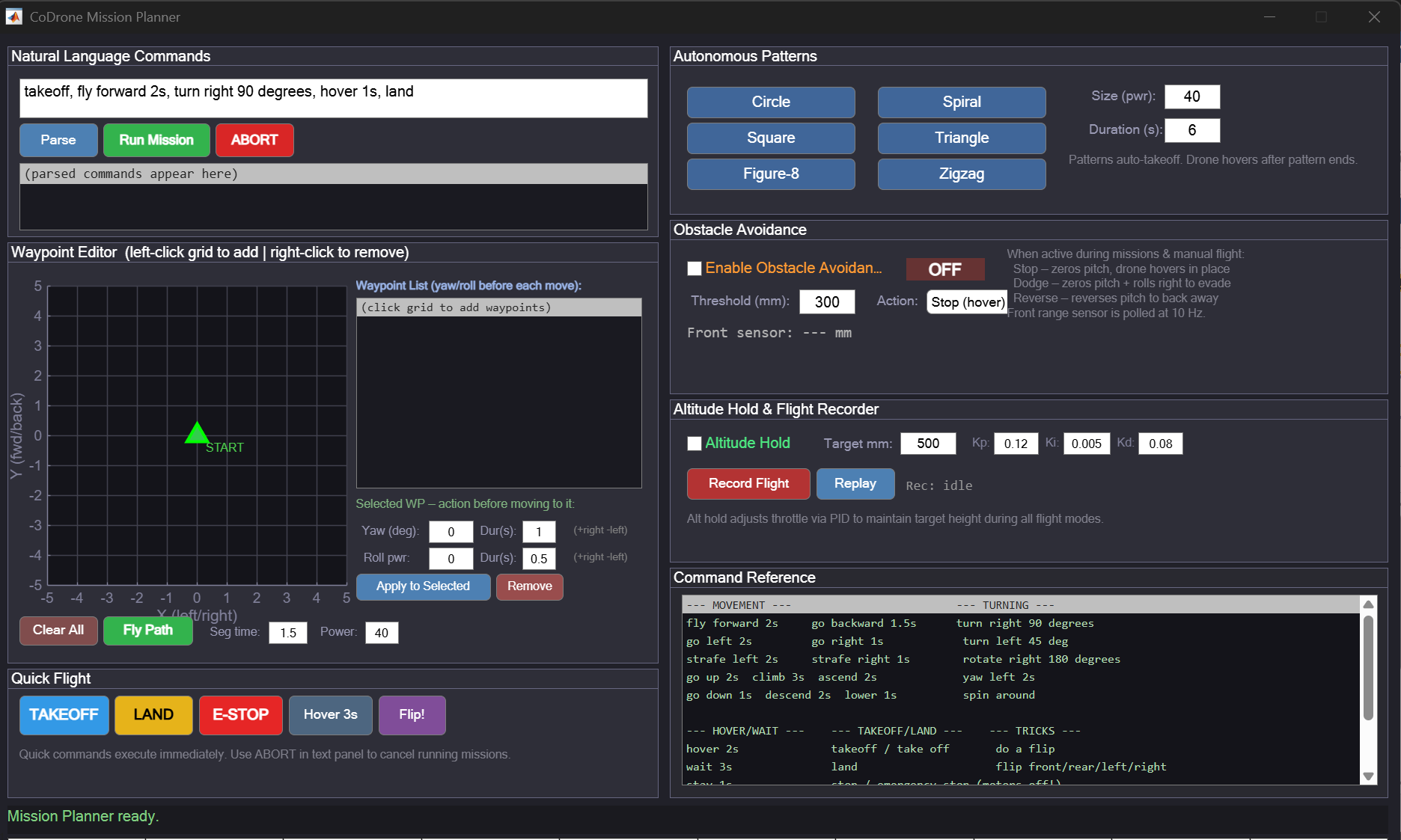}{\textwidth}{Screenshot of \texttt{CoDroneMission} with waypoint grid and parsed command list}
  \caption{Mission planner (\code{CoDroneMission}). Interface shows constrained-English command input, parsed command queue, interactive waypoint grid, parametric patterns, obstacle avoidance, altitude hold, and command reference panels.}
  \label{fig:gui_mission}
\end{figure*}

\subsection{Connection Diagnostic (\code{CoDroneDiagnose})}
\label{sec:app_diag}
\code{CoDroneDiagnose} (called with no arguments or a specific port name) performs a non-flying four-step audit designed to be pasted into troubleshooting reports: (1)~prints the MATLAB release, OS version, and all serial ports with descriptions, USB IDs, and availability; (2)~selects ports to probe (user-specified port, else all \code{0x0483} ports, else all non-Bluetooth ports to avoid multi-second outgoing Bluetooth hangs); (3)~runs \code{CoDroneEDU.probe} on each free candidate, printing received bytes, per-source frame counts, CRC errors, controller/drone model numbers, flight mode, battery, \code{LINK}-mode retry status, and verdict; and (4)~summarizes which port is ready or the recommended corrective action. Its underlying \code{probe} method was exercised across all eight emulated scenarios (Section~\ref{sec:verif_hs}).

% ============================================================================
\section{Verification Without Hardware}
\label{sec:verification}

To verify protocol encoding, connection classification, and text parsing reproducibly without physical drones, the toolkit was evaluated using an emulated Smart Controller on a virtual serial port. The test suite was first executed on the initial version of the toolkit, exposing six defects (one in \code{CoDroneEDU.m} and five in \code{CoDroneMission.m}). All six defects were fixed, and the suite was re-executed on the corrected code described in Section~\ref{sec:sourcefiles}. Both runs are reported below and are reproducible from the accompanying verification kit.

\subsection{Test Environment and Emulated Controller}
Verification ran on Ubuntu 24.04.5~LTS using GNU Octave~8.4.0~\cite{octave2023} with the \code{instrument-control} package~0.9.2~\cite{octave_ic}, \code{socat}~1.8.0.0~\cite{socat} for virtual serial-port pairs, Python~3.13 running the emulator and conformance oracle against \code{codrone-edu}~2.11~\cite{robolink_pypi}, and \code{MISS\_HIT}~0.9.44~\cite{misshit} for static analysis.

Because Octave~8 does not parse MATLAB \code{arguments} validation blocks, a preprocessing script (\code{octify.py}) generates a temporary test copy of \code{CoDroneEDU.m} that translates each \code{arguments} block into equivalent default assignments, numeric type casts (\code{int8}, \code{uint8}, \code{single}, \code{int16}, \code{uint16}), and membership checks without altering protocol or handshake logic; optionally, it inserts a byte tap after \code{write} in \code{transferPacket} to log transmitted frames. Shipped files remain unmodified. The text-parser nested functions (five in the initial version, nine in the corrected version) are extracted verbatim from \code{CoDroneMission.m} and tested standalone; to guard against MATLAB nested-function variable shadowing that standalone extraction cannot detect, the parser helpers avoid enclosing-scope variable names.

The Python Smart Controller emulator attaches to one end of a \code{socat} PTY pair while \code{CoDroneEDU} opens the other. It parses incoming frames and builds responses using the vendor library's checksum routine, answering controller \code{Information} requests and drone \code{State}, \code{Information}, \code{Attitude}, \code{Range}, \code{Motion}, and \code{Trim} requests while tracking flight state across \code{TakeOff} and \code{Landing} events. Eight scenarios inject normal and fault conditions (Table~\ref{tab:scenarios}).

\begin{table}[!t]
  \centering
  \caption{Emulated Smart Controller Verification Scenarios}
  \label{tab:scenarios}
  \footnotesize
  \begin{tabularx}{\columnwidth}{>{\raggedright\arraybackslash}p{1.35cm} Y >{\raggedright\arraybackslash}p{2.25cm}}
    \toprule
    \textbf{Scenario} & \textbf{Emulated Behavior} & \textbf{Expected Verdict} \\
    \midrule
    \code{ready} & Controller and drone reply; drone reports \code{Ready} & \code{ready} \\
    \code{notready} & Drone replies with \code{Accident} mode & \code{drone-not-ready} \\
    \code{nodrone} & Controller replies; drone never answers & \code{no-drone} \\
    \code{linkfix} & Drone answers only after \code{ModeController(LINK)} & \code{ready} \\
    \code{jrotc} & JROTC controller (\code{0x000C2001}); drone silent & \code{no-drone} (JROTC flagged) \\
    \code{silent} & No bytes returned (wrong port) & \code{no-controller} \\
    \code{garbage} & Random bytes and invalid-CRC frames & \code{no-controller} \\
    \code{noisy} & Like \code{ready}, but every reply prefixed by a false start marker claiming a 100-byte payload & \code{ready} \\
    \bottomrule
  \end{tabularx}
\end{table}

\subsection{Static Analysis}
\code{MISS\_HIT} reported zero lint findings in \code{CoDroneEDU.m}, \code{CoDroneMission.m}, and \code{CoDroneDiagnose.m}, and one low-severity style notice each in \code{CoDroneApp.m} and \code{example\_flight.m} regarding the R2021a \code{Name=Value} constructor syntax (Section~\ref{sec:requirements}). Metrics across the corrected codebase count 120 functions, zero global or persistent variables, and a median cyclomatic complexity (CC) of 2. Thirteen functions exceed CC = 10, led by \code{parseOneCommand} (CC = 38, reduced from 45 after replacing substring chains with whole-word patterns and four helpers of CC 1--2), \code{controlLoop} (CC = 34), and \code{CoDroneDiagnose} (CC = 24). These elevated scores reflect flat rule-dispatch and multi-input branching trees rather than deeply nested state mutations; eliminating global state keeps side effects localized to each file's single state struct.

\subsection{Packet Conformance}
A 30-step conformance script invoked every frame-transmitting public driver method (\code{get\_battery} and \code{get\_height} wrap \code{getState} and \code{get\_range} and were not repeated separately) while the tap logged all 40 emitted frames. Reference frames were generated programmatically by instantiating \code{codrone-edu} v2.11 packet classes and running the vendor checksum and serialization logic. During blocking take-off and landing, intermediate \code{State} polling requests were permitted alongside the primary command frames.

On the initial version, 29 of 30 steps matched byte for byte. The single mismatch occurred in \code{display\_clear}, which was manually coded from reading v2.8 source with an empty payload (\code{0A 55 80 00 70 20 03 F1}), whereas \code{codrone-edu}'s \code{DisplayClearAll} packet carries a 1-byte pixel value (\code{0A 55 80 01 70 20 01 AB 9A}). Automated conformance against the vendor classes caught this transcription defect immediately; after adding the 1-byte payload (\code{uint8(1)}), all 30 steps (40 frames) matched identically (Table~\ref{tab:conformance}), as did the three example frames in Fig.~\ref{fig:frame}. Note that conformance verifies byte-exact encoding of the packet type chosen by the toolkit rather than API-level policy choices (e.g., \code{LightMode} vs.\ \code{LightDefault}, Table~\ref{tab:vendor_diff}).

\begin{table*}[!t]
  \centering
  \caption{Byte-Level Packet Conformance of the Corrected Driver by Command Group}
  \label{tab:conformance}
  \footnotesize
  \begin{tabularx}{\textwidth}{>{\raggedright\arraybackslash}p{2.4cm} Y r r r}
    \toprule
    \textbf{Command Group} & \textbf{Tested Methods / Operations} & \textbf{Steps} & \textbf{Frames} & \textbf{Identical} \\
    \midrule
    Connection & Controller \code{Information} req., drone \code{State} req., drone \code{Information} req., zero control & 1 & 4 & 1 \\
    Control & \code{sendControl} ($\times 2$, incl.\ $\pm 100$), \code{sendControlPosition}, \code{sendControlDuration} (4 repeats + zero), \code{hover} & 5 & 9 & 5 \\
    Flight events & \code{takeoff}, \code{land}, 4 \code{flip} directions, \code{reset\_heading}, \code{emergency\_stop} & 8 & 11 & 8 \\
    Settings & \code{speed\_change} (levels 1, 2, 3) & 3 & 3 & 3 \\
    Sensor requests & \code{State}, \code{Attitude}, \code{Range}, \code{Motion}, \code{Trim} & 5 & 5 & 5 \\
    Lights \& sound & \code{set\_drone\_LED}, \code{drone\_LED\_off}, \code{controller\_LED}, \code{play\_note}, \code{play\_hz}, \code{buzzer\_off} & 6 & 6 & 6 \\
    Screen & \code{display\_clear} (failed before fix; identical after) & 1 & 1 & 1 \\
    Shutdown & \code{close} & 1 & 1 & 1 \\
    \midrule
    \textbf{Total} & & \textbf{30} & \textbf{40} & \textbf{30} \\
    \bottomrule
  \end{tabularx}
\end{table*}

\subsection{Connection Handshake}
\label{sec:verif_hs}
For each emulated scenario, a test script ran \code{connect()}, \code{close()}, and \code{CoDroneEDU.probe()}. All eight scenarios produced the expected verdict in both initial and corrected runs (Table~\ref{tab:handshake_res}). Measured durations reflect built-in handshake waits on a virtual PTY rather than physical USB/RF latency; timings between runs varied by at most 0.1\,s, and only byte/CRC counts in \code{garbage} differed (6,768 bytes and 63 errors initially vs.\ 6,912 bytes and 72 errors after) due to timing-dependent random streaming.

\begin{table*}[!t]
  \centering
  \caption{Connection Handshake Results Across Emulated Scenarios (Corrected Driver)}
  \label{tab:handshake_res}
  \footnotesize
  \begin{tabularx}{\textwidth}{>{\raggedright\arraybackslash}p{1.8cm} >{\raggedright\arraybackslash}p{2.65cm} r Y}
    \toprule
    \textbf{Scenario} & \textbf{Verdict} & \textbf{Time} & \textbf{Key Observation} \\
    \midrule
    \code{ready} & \code{ready} & 0.2\,s & Controller and drone model numbers read \\
    \code{notready} & \code{drone-not-ready} & 3.0\,s & 15 \code{State} replies; message names \code{Accident} mode \\
    \code{nodrone} & \code{no-drone} & 5.1\,s & \code{LINK} recovery attempted; drone remained silent \\
    \code{linkfix} & \code{ready} & 3.4\,s & \code{LINK} command sent; drone answered afterwards \\
    \code{jrotc} & \code{no-drone} & 5.1\,s & Message identifies JROTC-edition controller \\
    \code{silent} & \code{no-controller} & 3.0\,s & Port closed; no control packet written \\
    \code{garbage} & \code{no-controller} & 3.1\,s & 6,912 bytes, 72 CRC errors, 0 valid frames \\
    \code{noisy} & \code{ready} & 1.1\,s & 5 corrupted frames skipped; drone model unread (see text) \\
    \bottomrule
  \end{tabularx}
\end{table*}

The \code{linkfix} scenario confirms that conditional \code{LINK}-mode recovery activates only when needed and succeeds in emulation. The \code{noisy} scenario validates 1-byte resynchronization on corrupted headers, while also revealing a subtle property of length-prefixed framing: because the emulator prefixed the single-shot Step~4 drone \code{Information} reply (21 bytes) with a false header declaring $N = 100$ bytes, \code{parseBuffer} observed fewer than $100 + 8$ bytes remaining in \code{rxBuf} and waited for more data rather than advancing past the false start marker. Because no further packets arrived during Step~4, the valid \code{Information} frame remained buffered unread behind the incomplete false frame.

\subsection{Constrained-English Text Parser}
The parser was evaluated against a pre-specified corpus of 72 phrases---38 documented phrasings (\code{D01}--\code{D38}) from the in-app reference and README, 29 natural rewordings (\code{V01}--\code{V29}), and 5 unsupported requests (\code{U01}--\code{U05}, such as metric distances, ``go home,'' and ``do a barrel roll,'' which pass only if rejected)---plus 21 regression edge cases added alongside the fixes, for \textbf{93 phrases in total}.

In the initial version, the parser handled 36/38 documented phrasings (94.7\%), 15/29 rewordings (51.7\%), 0/5 unsupported requests, and 7/21 edge cases (58/93 overall). Table~\ref{tab:parser_acc} summarizes both runs, and Table~\ref{tab:parser_fixes} categorizes the initial failures and their fixes. Most notably, MATLAB regular expressions treat \code{\textbackslash b} as a backspace character rather than a word boundary~\cite{mathworks_regexp}, causing \code{\textbackslash bthen\textbackslash b} never to split multi-step missions until replaced with \code{\textbackslash<then\textbackslash>}. After correction, all 93 phrases passed.

\begin{table}[!t]
  \centering
  \caption{Text Parser Accuracy Before and After Corrections (Phrases Handled as Intended)}
  \label{tab:parser_acc}
  \footnotesize
  \begin{tabularx}{\columnwidth}{Y r r r}
    \toprule
    \textbf{Category} & \textbf{Phrases} & \textbf{Initial} & \textbf{Corrected} \\
    \midrule
    Documented (\code{D01}--\code{D38}) & 38 & 36 (94.7\%) & 38 (100\%) \\
    Rewordings (\code{V01}--\code{V29}) & 29 & 15 (51.7\%) & 29 (100\%) \\
    Unsupported (\code{U01}--\code{U05}; reject) & 5 & 0 (0.0\%) & 5 (100\%) \\
    Regression edge cases & 21 & 7 (33.3\%) & 21 (100\%) \\
    \midrule
    \textbf{Total} & \textbf{93} & \textbf{58 (62.4\%)} & \textbf{93 (100\%)} \\
    \bottomrule
  \end{tabularx}
\end{table}

\begin{table*}[!t]
  \centering
  \caption{Initial Text-Parser Failure Causes and Corresponding Corrections}
  \label{tab:parser_fixes}
  \footnotesize
  \begin{tabularx}{\textwidth}{>{\raggedright\arraybackslash}p{3.2cm} >{\raggedright\arraybackslash}p{1.9cm} Y Y}
    \toprule
    \textbf{Root Cause} & \textbf{Example IDs} & \textbf{Initial Failure Behavior} & \textbf{Correction} \\
    \midrule
    \code{\textbackslash b} is backspace in MATLAB regex~\cite{mathworks_regexp} & D35, D37, V19, V20 & \code{\textbackslash bthen\textbackslash b} never splits; ``takeoff then fly forward 2s then land'' runs only \code{LAND} & Replace with MATLAB word anchors \code{\textbackslash<then\textbackslash>} \\
    ``and'' not a separator & V25, V26 & ``takeoff and land'' runs only \code{LAND} & Split on \code{\textbackslash<and\textbackslash>} before a command word \\
    Substring keyword match & V27, U05 & ``landing pad'' triggers \code{LAND}; ``return'' triggers \code{turn} & Whole-word helper \code{hasWord} (\code{\textbackslash<...\textbackslash>}) \\
    Permissive duration regex & V24 & ``at 40 speed for 1 second'' parses ``40 s'' as 40\,s & Require word boundary \code{\textbackslash>} after time unit \\
    Missing vocabulary / sign & V11, V13, V28 & ``counterclockwise'', ``spin left'', ``higher'' ignored or fly forward & Add negative-yaw synonyms and ``higher'' $\rightarrow$ throttle up \\
    No 180$^\circ$ idiom & V12 & ``turn around'' defaults to 1\,s yaw & Map ``turn around'' to $180^\circ$ \\
    Number words \& ms & V21--V23 & ``two seconds'', ``ninety degrees'', ``500 ms'' fall back to defaults & Add number-word converter and millisecond regex \\
    No diagonal moves & V29 & ``forward and right'' executes forward pitch only & Add combined-axis diagonal rule (Table~\ref{tab:parser_rules}, Rule~8) \\
    No rejection mechanism & U01--U05 & Unsupported inputs execute default 1.5\,s moves & Add Rules~0 and~10; refuse queue containing \code{'reject'} \\
    \bottomrule
  \end{tabularx}
\end{table*}

Because the 72-phrase corpus and 21 edge cases were authored by the developers and the fixes were engineered against them, the 93/93 post-fix score is strictly a \textbf{regression verification result}, not an independent estimate of generalization to unseen student phrasing. Independent user evaluation is planned as Experiment~E7 (Section~\ref{sec:eval_plan}).

\subsection{Scope and Threats to Validity}
The verification suite establishes byte-level protocol fidelity against \code{codrone-edu} v2.11, correct fault classification across eight emulated link conditions, and regression coverage of the text parser. It does \textbf{not} establish flight dynamics performance, physical USB/RF round-trip latency, undocumented controller firmware edge cases, or classroom usability. Running \code{CoDroneEDU.m} under GNU Octave rather than MATLAB introduces a runtime threat to validity; however, all tested paths rely on standard integer/byte array primitives whose behavior matches MATLAB, and where regex semantics differed (\code{\textbackslash b}), MATLAB's documented behavior~\cite{mathworks_regexp} served as the ground truth.

% ============================================================================
\section{Qualitative Hardware Demonstration}
\label{sec:demo}

\begin{figure}[!t]
  \centering
  \maybegraphic{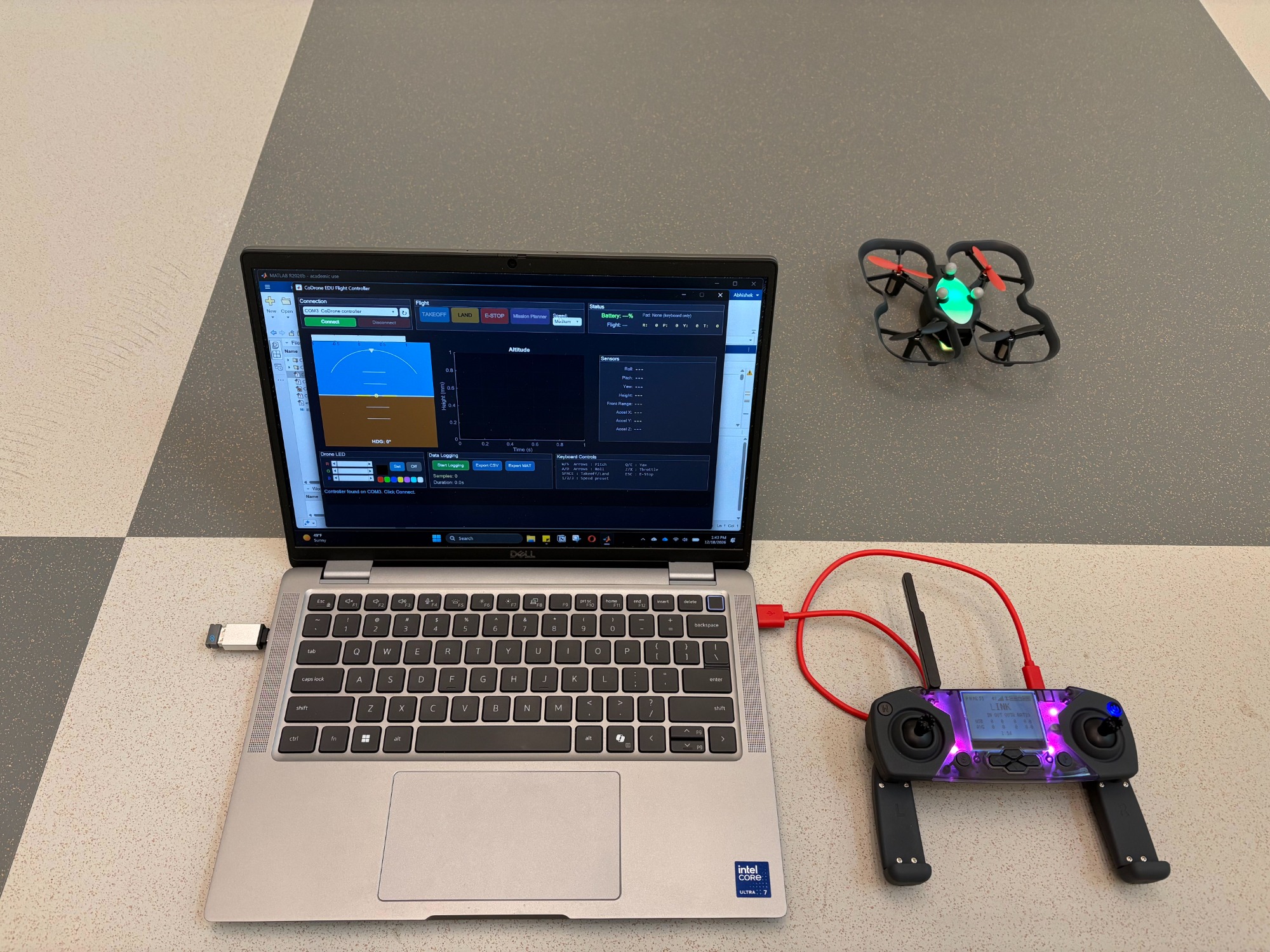}{\columnwidth}{Photograph of host computer, Smart Controller, and connected CoDrone EDU}
  \caption{Hardware demonstration setup on the indoor arena floor: Dell laptop running \code{CoDroneApp} in MATLAB R2026b automatically identifying the Smart Controller via USB vendor ID (\code{COM3 CoDrone controller}, status ``Controller found on COM3. Click Connect.''), Smart Controller in \code{LINK} mode over USB, and standard-edition CoDrone EDU.}
  \label{fig:hw_setup}
\end{figure}

\begin{figure}[!t]
  \centering
  \maybegraphic{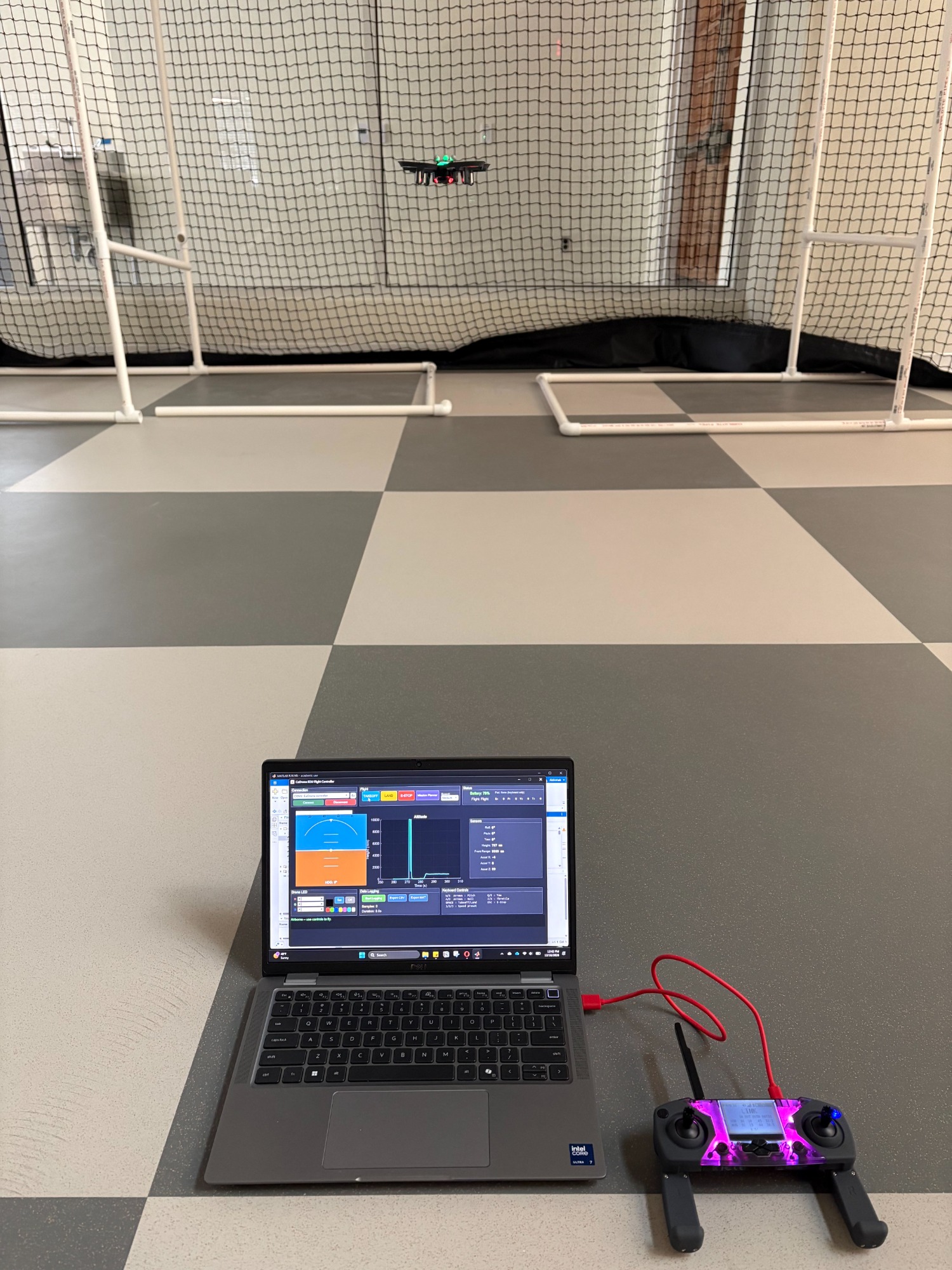}{0.88\columnwidth}{Photograph of the CoDrone EDU airborne under toolkit control}
  \caption{CoDrone EDU hovering indoors inside a netted test arena under \code{CoDroneApp} control. The Smart Controller relays commands in \code{LINK} mode while \code{CoDroneApp} displays live flight telemetry (\code{Flight: Flight}, \code{Battery: 75\%}, \code{Height: 757 mm}, status ``Airborne --- use controls to fly.'').}
  \label{fig:hw_flight}
\end{figure}

To confirm end-to-end operation with physical hardware beyond virtual-serial emulation, the toolkit was exercised with a standard-edition CoDrone EDU and Smart Controller on a Dell laptop (Intel Core Ultra 7) running Windows~11 and MATLAB R2026b (controller firmware [version], drone firmware [version]) inside a netted indoor flight arena with a high-contrast tiled floor. Fig.~\ref{fig:hw_setup} shows the hardware setup with \code{CoDroneApp} automatically identifying the Smart Controller on \code{COM3} via the Windows Registry USB vendor ID lookup (\code{0x0483}), and Fig.~\ref{fig:hw_flight} shows the quadcopter hovering indoors under \code{CoDroneApp} control.

This qualitative demonstration verifies that the native \code{serialport} link, connection handshake, flight commands, and live telemetry displays operate with physical CoDrone EDU hardware on the tested configuration. Quantitative measurements of link timing, connection reliability across machines, closed-loop altitude hold, obstacle stopping distance, and trajectory accuracy have not yet been collected and are detailed in Section~\ref{sec:eval_plan}.

% ============================================================================
\section{Limitations and Planned Flight Evaluation}
\label{sec:limitations}

\subsection{Architectural Limitations and Design Trade-Offs}
\label{sec:lim_arch}
The toolkit's primary architectural limitation is the \textbf{absence of arbitration on the control channel} (Fig.~\ref{fig:pipeline}). \code{CoDroneApp}'s 20\,Hz control loop (whenever \code{app.flying} is \code{true}), \code{CoDroneMission}'s executor, and \code{CoDroneMission}'s 10\,Hz \code{featureLoop} all call \code{sendControl} independently. Because \code{app.flying} is set only by \code{CoDroneApp}'s own take-off handler, a mission launched from the ground via \code{CoDroneMission}'s \code{takeoff} command is \emph{not} diluted by \code{CoDroneApp}; however, launching a mission after taking off from \code{CoDroneApp} causes \code{CoDroneApp}'s zero-stick packets to dilute mission commands, and enabling obstacle avoidance or altitude hold during manual flight causes \code{featureLoop} and \code{CoDroneApp} to compete.

Table~\ref{tab:limitations} organizes this and the remaining architectural, sensing, safety, and coverage limitations into four engineering themes alongside their planned remedies. Additionally, several code paths have not yet been exercised on target hardware: the macOS port-discovery heuristic with a live controller (Windows~11 Registry VID discovery was confirmed on \code{COM3} in Fig.~\ref{fig:hw_setup}), standalone \code{CoDroneDiagnose} execution on the desktop PC that originally exhibited port mis-selection, whether MATLAB can interrupt inside \code{serialport/write}, and physical unit scale factors for raw \code{Motion} readings.

\begin{table*}[!t]
  \centering
  \caption{Architectural Limitations, Operational Impact, and Planned Remedies}
  \label{tab:limitations}
  \footnotesize
  \begin{tabularx}{\textwidth}{>{\raggedright\arraybackslash}p{2.3cm} Y Y Y}
    \toprule
    \textbf{Theme} & \textbf{Limitation} & \textbf{Impact} & \textbf{Planned Remedy} \\
    \midrule
    Control \& concurrency & Three unarbitrated callers write \code{Control} packets; blocking \code{pause(0.04)} polls inside \code{sensorLoop}, \code{featureLoop}, and \code{sendControlTimed} interleave on one thread & Manual-to-mission dilution if taken off in \code{CoDroneApp}; background safety fights manual pilot; effective mission rate drops below Table~\ref{tab:rates} bounds & Centralize transmission in one priority arbiter (mission $>$ safety override $>$ manual); share a single \code{Range} poll per cycle \\
    Sensing \& estimation & Cached payloads lack timestamps; waypoints and patterns run open-loop without external localization; waypoint default \code{yawDur} overrides \code{yawDeg} and translations follow body frame; barometer/flow/color sensors lack public getters & Stale sensor values on dropped replies; open-loop drift; heading mismatch after waypoint yaw & Timestamp each cached packet and expire stale reads; rotate waypoint vectors by accumulated yaw (or enforce headless mode); add remaining sensor getters \\
    Safety \& command semantics & Bare ``stop'' cuts motors (``fly forward 2s then stop'' falls mid-air); \code{takeoff}/\code{land} return silently on timeout; flips run below 50\% battery; connect does not reset flight/headless mode; uncalibrated $80^\circ/\text{s}$ yaw model and fixed-$\Delta t$ PID with derivative kick & Accidental mid-air motor cut; mission runs after failed take-off; inherited flight modes from other tools; uncalibrated turn/spin angles & Map bare ``stop'' to hover/land (reserve motor cut for ``emergency stop'' / E-STOP); raise error on take-off timeout; guard flips at $<50\%$ battery; reset \code{Position}/\code{Headless=Off} on connect; measure $\Delta t$ and calibrate yaw rate (E6) \\
    Verification \& portability & Emulation ran in Octave on Linux; parser evaluated on developer-authored corpus; replay ignores recorded timestamps; R2021a required by two \code{Name=Value} calls & Hardware/OS edge cases and unseen student phrasing not yet measured; fast replay when features active & Run hardware suite E1--E7 (Section~\ref{sec:eval_plan}); honor timestamps on replay; use comma-separated syntax for R2019b support \\
    \bottomrule
  \end{tabularx}
\end{table*}

\subsection{Planned Flight Evaluation}
\label{sec:eval_plan}
Table~\ref{tab:experiments} defines the planned empirical evaluation protocol. Every flight trial will log controller and drone firmware versions, hardware edition, MATLAB release, OS and computer model, starting battery percentage, and floor texture and illumination (which directly affect optical-flow stabilization). A subsequent classroom usability study (System Usability Scale and task-completion times) will require institutional ethics review prior to participant recruitment.

\begin{table*}[!t]
  \centering
  \caption{Planned Quantitative Hardware and User Evaluation Experiments}
  \label{tab:experiments}
  \footnotesize
  \begin{tabularx}{\textwidth}{>{\raggedright\arraybackslash}p{0.6cm} >{\raggedright\arraybackslash}p{2.9cm} Y Y}
    \toprule
    \textbf{ID} & \textbf{Experiment} & \textbf{Protocol} & \textbf{Reported Metrics} \\
    \midrule
    E1 & Link timing \& achieved rates & 500 timed \code{getState()} calls; timestamp \code{sendControl} intervals while idle, in mission, and with both features active & Mean, SD, 95th-percentile read latency; achieved Hz vs.\ Table~\ref{tab:rates} \\
    E2 & Cross-machine connection reliability & 10 connect/disconnect cycles on $\ge 3$ computers (including original failing PC), comparing first-free-port vs.\ USB VID discovery & Success rate and verdict distribution \\
    E3 & Altitude hold performance & 60\,s holds at 300, 500, and 700\,mm plus 300 $\rightarrow$ 600\,mm step across $\ge 2$ PID gain sets (logged inside control loop) & Mean error, SD, overshoot, 5\% settling time \\
    E4 & Obstacle avoidance & Approach flat barrier from 1.5\,m at powers 30, 50, and 70; 10 runs per action (\code{Stop}, \code{Dodge}, \code{Reverse}) & Closest approach vs.\ threshold, contact count, lateral clearance \\
    E5 & Trajectory geometry & External position tracking (motion capture or overhead camera); 5 trials per pattern and 4-waypoint square with/without yaw & Path tracking error, loop-closure error, repeatability \\
    E6 & Yaw-rate calibration & Command yaw 80 for 0.5--3.0\,s; measure heading change via \code{get\_attitude()} & Measured yaw rate ($^\circ$/s) to calibrate Rule~7 and Rule~5 spin duration \\
    E7 & Independent parser evaluation & 10--20 students write 5 flight tasks in plain English without viewing the command reference & Out-of-sample accuracy and top failure modes \\
    \bottomrule
  \end{tabularx}
\end{table*}

% ============================================================================
\section{Conclusion}
\label{sec:conclusion}

This paper presented a native, toolbox-free MATLAB toolkit for the Robolink CoDrone EDU that communicates directly with the Smart Controller over USB serial without a Python bridge. In doing so, it addresses an emerging gap in engineering education created by the discontinuation of both MathWorks-supported classroom mini-drone platforms and the lack of official MATLAB support for the CoDrone EDU. The paper documented the binary serial protocol recovered from the vendor's publicly distributed Python library, presented a diagnostic port-discovery and handshake protocol with conditional \code{LINK}-mode recovery, and described a manual flight interface, unified three-mode mission planner, and connection diagnostic built solely on base MATLAB.

Hardware-free verification using an emulated Smart Controller over a virtual serial link, static analysis, and a 93-phrase parser suite exposed six defects before flight testing. Following correction, all 30 driver command paths produced frames byte-identical to \code{codrone-edu} v2.11, all eight emulated connection scenarios returned the expected verdict, and the constrained-English parser passed all 93 regression phrases while rejecting unsupported commands. Qualitative testing confirmed operation with physical hardware. Future work will implement centralized control-channel arbitration, complete the quantitative hardware and student evaluation suite (E1--E7), expose additional onboard sensors, and explore closed-loop position control and Simulink integration.

% ============================================================================
\appendices

\section{Protocol Constants and Decoded Enumerations}
\label{app:constants}
\setcounter{table}{0}
\renewcommand{\thetable}{\thesection\arabic{table}}
\renewcommand{\theHtable}{\thesection\arabic{table}}

Table~\ref{tab:app_constants} lists all 78 named protocol constants defined in \code{CoDroneEDU.m} along with the additional flight-mode codes decoded in \code{flightModeName}.

\begin{table*}[!t]
  \centering
  \caption{Protocol Constants and Decoded Enumerations in \code{CoDroneEDU.m} (Values Agree with \code{codrone-edu} v2.11)}
  \label{tab:app_constants}
  \footnotesize
  \begin{tabularx}{\textwidth}{>{\raggedright\arraybackslash}p{3.1cm} Y}
    \toprule
    \textbf{Group} & \textbf{Values} \\
    \midrule
    Start markers (2) & \code{0x0A}, \code{0x55} \\
    Device addresses (5) & \code{None} \code{0x00}, \code{Drone} \code{0x10}, \code{Controller} \code{0x20}, \code{Link} \code{0x30}, \code{Base} \code{0x70} \\
    Data types (29) & \code{None} \code{0x00}, \code{Ping} \code{0x01}, \code{Ack} \code{0x02}, \code{Error} \code{0x03}, \code{Request} \code{0x04}, \code{Address} \code{0x06}, \code{Information} \code{0x07}, \code{Control} \code{0x10}, \code{Command} \code{0x11}, \code{Pairing} \code{0x12}, \code{LightManual} \code{0x20}, \code{LightMode} \code{0x21}, \code{LightEvent} \code{0x22}, \code{LightDefault} \code{0x23}, \code{State} \code{0x40}, \code{Attitude} \code{0x41}, \code{Position} \code{0x42}, \code{Altitude} \code{0x43}, \code{Motion} \code{0x44}, \code{Range} \code{0x45}, \code{Flow} \code{0x46}, \code{Count} \code{0x50}, \code{Bias} \code{0x51}, \code{Trim} \code{0x52}, \code{Motor} \code{0x60}, \code{Buzzer} \code{0x62}, \code{Button} \code{0x70}, \code{DisplayClear} \code{0x80}, \code{DisplayString} \code{0x86} \\
    Command types (11) & \code{None} \code{0x00}, \code{Stop} \code{0x01}, \code{ModeControlFlight} \code{0x02}, \code{Headless} \code{0x03}, \code{ControlSpeed} \code{0x04}, \code{ClearBias} \code{0x05}, \code{ClearTrim} \code{0x06}, \code{FlightEvent} \code{0x07}, \code{SetDefault} \code{0x08}, \code{ModeController} \code{0x0A}, \code{Link} \code{0x0B} \\
    Flight events (9) & \code{Stop} \code{0x10}, \code{TakeOff} \code{0x11}, \code{Landing} \code{0x12}, \code{Reverse} \code{0x13}, \code{FlipFront} \code{0x14}, \code{FlipRear} \code{0x15}, \code{FlipLeft} \code{0x16}, \code{FlipRight} \code{0x17}, \code{ResetHeading} \code{0xA0} \\
    Flight modes decoded (\code{State}) & Named constants (7): \code{None} \code{0x00}, \code{Ready} \code{0x10}, \code{Start} \code{0x11}, \code{TakeOff} \code{0x12}, \code{Flight} \code{0x13}, \code{Landing} \code{0x14}, \code{Stop} \code{0x20}. Additional values decoded in \code{flightModeName} (5): \code{Flip} \code{0x15}, \code{Reverse} \code{0x16}, \code{Accident} \code{0x30}, \code{Error} \code{0x31}, \code{Test} \code{0x40} \\
    Controller modes (1) & \code{LINK} \code{0x80} \\
    Buzzer modes (6) & \code{Stop} \code{0}, \code{Mute} \code{1}, \code{Scale} \code{3}, \code{ScaleReserve} \code{4}, \code{Hz} \code{5}, \code{HzReserve} \code{6} \\
    Drone body light modes (6) & \code{Hold} \code{0x22}, \code{Flicker} \code{0x23}, \code{Dimming} \code{0x25}, \code{Sunrise} \code{0x26}, \code{Sunset} \code{0x27}, \code{Rainbow} \code{0x28} \\
    USB \& edition identifiers & Controller VID \code{'0483'} (1 constant); \code{CRC\_TABLE} (1 constant, 256 \code{uint16} entries); upper 16 bits \code{0x000C} of \code{modelNumber} identify JROTC-edition hardware (e.g., \code{0x000C2001}) \\
    \bottomrule
  \end{tabularx}
\end{table*}

\section{Driver Public Interface}
\label{app:api}
\setcounter{table}{0}
\renewcommand{\thetable}{\thesection\arabic{table}}
\renewcommand{\theHtable}{\thesection\arabic{table}}

Table~\ref{tab:app_api} summarizes the public properties and methods of the \code{CoDroneEDU} class, and Listing~\ref{lst:minimal} shows a minimal programmatic flight sequence.

\begin{table*}[!t]
  \centering
  \caption{Public Properties and Methods of the \code{CoDroneEDU} Handle Class}
  \label{tab:app_api}
  \footnotesize
  \begin{tabularx}{\textwidth}{>{\raggedright\arraybackslash}p{6.2cm} Y}
    \toprule
    \textbf{Members} & \textbf{Description} \\
    \midrule
    \code{connect(port)}, \code{close()} & Open, verify, and safely release the serial link (\code{port} optional for USB VID auto-detection) \\
    \code{PortName}, \code{IsConnected}, \code{LinkStatus}, \code{LinkMessage}, \code{ControllerModel}, \code{DroneModel} & Read-only properties reporting link state, handshake verdict/message, and reported model numbers \\
    \code{takeoff()}, \code{land()}, \code{emergency\_stop()}, \code{hover(s)} & Flight events, immediate motor stop, and zero-control hold \\
    \code{sendControl(r, p, y, t)}, \code{sendControlDuration(r, p, y, t, s)} & Stick commands (validated as \code{int8}; nominal range $-100$ to $100$) \\
    \code{sendControlPosition(x, y, z, v, heading, rotVel)} & Position-mode command (m, m/s, $^\circ$, $^\circ$/s; accuracy depends on optical flow) \\
    \code{flip(dir)}, \code{reset\_heading()}, \code{speed\_change(level)} & Aerial flips (\code{'front'}, \code{'rear'}, \code{'left'}, \code{'right'}), heading reset, and firmware speed level (\code{1}--\code{3}) \\
    \code{getState()}, \code{get\_battery()}, \code{get\_attitude()}, \code{get\_range()}, \code{get\_motion()}, \code{get\_height()}, \code{get\_trim()} & Polled sensor and state getters \\
    \code{set\_drone\_LED(r, g, b, brightness)}, \code{drone\_LED\_off()}, \code{controller\_LED(r, g, b, brightness)} & Drone and controller RGB LED control \\
    \code{play\_note(n, ms)}, \code{play\_hz(f, ms)}, \code{buzzer\_off()}, \code{CoDroneEDU.noteIndex(name)} & Controller buzzer tones and musical-note index helper \\
    \code{display\_clear()} & Clears the Smart Controller LCD (\code{DisplayClearAll}, pixel = \code{1}) \\
    \code{CoDroneEDU.findPorts()}, \code{CoDroneEDU.probe(port)}, \code{CoDroneEDU.listPorts()} & Static serial-port discovery, probing, and listing utilities \\
    \bottomrule
  \end{tabularx}
\end{table*}

\begin{lstlisting}[style=matlabstyle, caption={Minimal flight script with the \code{CoDroneEDU} driver.}, label={lst:minimal}]
d = CoDroneEDU();
d.connect('COM5');                       % or d.connect() for USB VID auto-detection
disp(d.LinkMessage)                      % handshake verdict message
d.takeoff();
d.sendControlDuration(0, 30, 0, 0, 1.0); % pitch forward at 30 for 1 s
d.hover(1);
d.land();
d.close();
\end{lstlisting}

% ===========
\section*{Statements}

\textbf{Use of generative AI.} Portions of the source code generated errors which were rectified using Anthropic Claude Opus 5.5. The ReadMe file for the code repository was generated using the same model. The authors defined all system requirements and architectural trade-offs, reviewed and validated the protocol implementation through automated byte-level conformance testing, conducted hardware demonstrations, verified all technical claims against the source code and literature, and take full responsibility for the content of this manuscript.

\textbf{Code and data availability.} The MATLAB toolkit source files (\code{CoDroneEDU.m}, \code{CoDroneApp.m}, \code{CoDroneMission.m}, \code{CoDroneDiagnose.m}, \code{example\_flight.m}) are publicly available at \url{https://github.com/abhishekphadke/CoDrone-app} under the PolyForm Noncommercial License 1.0.0 (free for educational, personal, and non-commercial research use with mandatory attribution; separate commercial licensing is available from the author). The hardware-free verification kit (Python emulator, \code{octify.py}, parser corpora, and raw pre-/post-fix verification logs) will be archived alongside the release at the same repository.

\textbf{Conflict of interest.} The authors declare no conflict of interest.

% ==================================
\clearpage
\bibliographystyle{IEEEtran}
\bibliography{references}

\end{document}